\documentclass[10pt,twocolumn,letterpaper]{article}

\usepackage{wacv}   

\definecolor{wacvblue}{rgb}{0.21,0.49,0.74}
\definecolor{oursblue}{RGB}{232,242,255}
\usepackage[breaklinks,colorlinks,allcolors=wacvblue]{hyperref}
\usepackage[table]{xcolor}

\usepackage{booktabs}
\usepackage{multirow}
\usepackage{graphicx}
\usepackage{tabularx}
\usepackage{makecell}
\usepackage{array}
\usepackage{amsmath}
\usepackage{algorithm}
\usepackage{algpseudocode}
\usepackage{tocloft}
\cftpagenumbersoff{section}
\cftpagenumbersoff{subsection}
\cftpagenumbersoff{subsubsection}

\newcommand{\avggain}[2]{#1{\raisebox{0.15ex}{\tiny\,(+#2)}}}
\newcommand{\boldavggain}[2]{\textbf{#1}{\raisebox{0.15ex}{\tiny\,(+#2)}}}

\def\wacvPaperID{929}
\def\confName{WACV}
\def\confYear{2027}
  
\title{Nuisance-Controlled Learning for Robust Cloth-Changing Gait Recognition}

\author{
Egene Chung$^{1}$,\quad
Jeongin Kim$^{1}$,\quad
Mingyeong Song$^{1}$,\quad
Jaeyi Sung$^{1}$,\\
Eunji Jung$^{2}$,\quad
Taeyong Lee$^{1}$,\quad
Junhyug Noh$^{1,*}$\\[0.4em]
$^{1}$Ewha Womans University\qquad
$^{2}$University of Michigan \\[0.1em]
{\tt\small \{egene, jn.kim, smk0219, hellojaeyi98, tlee, junhyug\}@ewha.ac.kr, eunjjung@umich.edu}\\[0.1em]
{\small Project Page: \url{https://ncgait.github.io/}}
}

\begin{document}
\maketitle
\begingroup
\renewcommand{\thefootnote}{\fnsymbol{footnote}}
\footnotetext[1]{Corresponding author: J. Noh (junhyug@ewha.ac.kr).}
\endgroup

% IEEE Copyright
\AddToHookNext{shipout/foreground}{%
  \put(36pt,\dimexpr 12pt-\paperheight\relax){%
    \parbox[b]{\dimexpr\paperwidth-72pt\relax}{%
      \centering
      \fontsize{6}{7}\selectfont
      \textcopyright\ 2027 IEEE.
      Personal use of this material is permitted.
      Permission from IEEE must be obtained for all other uses, in any current or future media, including reprinting/republishing this material for advertising or promotional purposes, creating new collective works, for resale or redistribution to servers or lists, or reuse of any copyrighted component of this work in other works.
    }%
  }%
}

\addtocontents{toc}{\protect\setcounter{tocdepth}{-1}}

\begin{abstract}
Silhouette-based gait recognition is attractive for long-distance person identification because it suppresses RGB appearance shortcuts such as color, texture, and background.
However, silhouettes remain sensitive to nuisance factors such as clothing and viewpoint changes, while standard identity-balanced PK sampling does not explicitly control these nuisance relations within a mini-batch.
As a result, same-identity positives and different-identity negatives can provide nuisance-entangled metric supervision.
To address this issue, we propose a nuisance-controlled learning framework for robust cloth-changing gait recognition.
Our method combines a Nuisance-Controlled Block (NCB) Sampler that constructs shared-viewpoint nuisance-condition blocks, Part-wise Gated Feature Correction (PGFC) that selectively corrects nuisance-sensitive part-wise embeddings, and View-Matched Top-$k$ Negative Mining that selects hard negatives under matched viewpoints in the corrected metric space.
On CCPG, our method improves DeepGaitV2 from 83.0\% to 86.8\% under the gait protocol and from 93.9\% to 95.6\% under the ReID protocol, together with consistent gains in mAP and mINP.
Additional experiments on CASIA-B* and SUSTech1K show consistent improvements across datasets, while robustness analyses indicate that the nuisance relations required during training can also be approximated when manual nuisance annotations are incomplete or unavailable.
\end{abstract}

\section{Introduction}
\label{sec:intro}

Gait recognition aims to identify individuals from walking patterns and is useful for long-distance surveillance, where facial details or high-resolution appearance cues are often unavailable~\cite{sepas2023deep}.
Silhouette-based gait recognition is attractive in this setting because it suppresses RGB appearance shortcuts such as color, texture, and background~\cite{lin2022gaitgl,chao2022gaitset,fan2023opengait}.
However, clothing, carrying conditions, and camera viewpoints can still substantially alter silhouette contours and motion patterns without changing identity~\cite{yu2006framework,li2023ccpg,dong2024hybridgait,cai2026barbiegait}.

Recent gait recognition methods improve robustness through stronger architectures~\cite{fan2025opengait,fan2023opengait}, invariant or causal modeling~\cite{huang2025learning,wang2025gaitc}, foundation-model-assisted representations~\cite{yang2025bridging,huang2026vocabulary}, and generative modeling~\cite{xiong2026gait}.
Nevertheless, nuisance factors affect not only the extracted representation but also the metric supervision used during training.
A common choice is identity-balanced PK sampling, where each mini-batch contains \(P\) identities and \(K\) samples per identity~\cite{fan2023opengait,fan2025opengait,hermans2017defense}.
While this balances identity labels, it does not control nuisance-condition or viewpoint relations.
Same-identity positives can therefore differ simultaneously in condition and viewpoint, while different-identity negatives can be compared under mismatched viewpoints.
Hard-negative mining can further select examples whose apparent difficulty partly arises from nuisance mismatch rather than identity ambiguity.

\begin{figure*}[t!]
\centering
\includegraphics[width=0.95\textwidth]{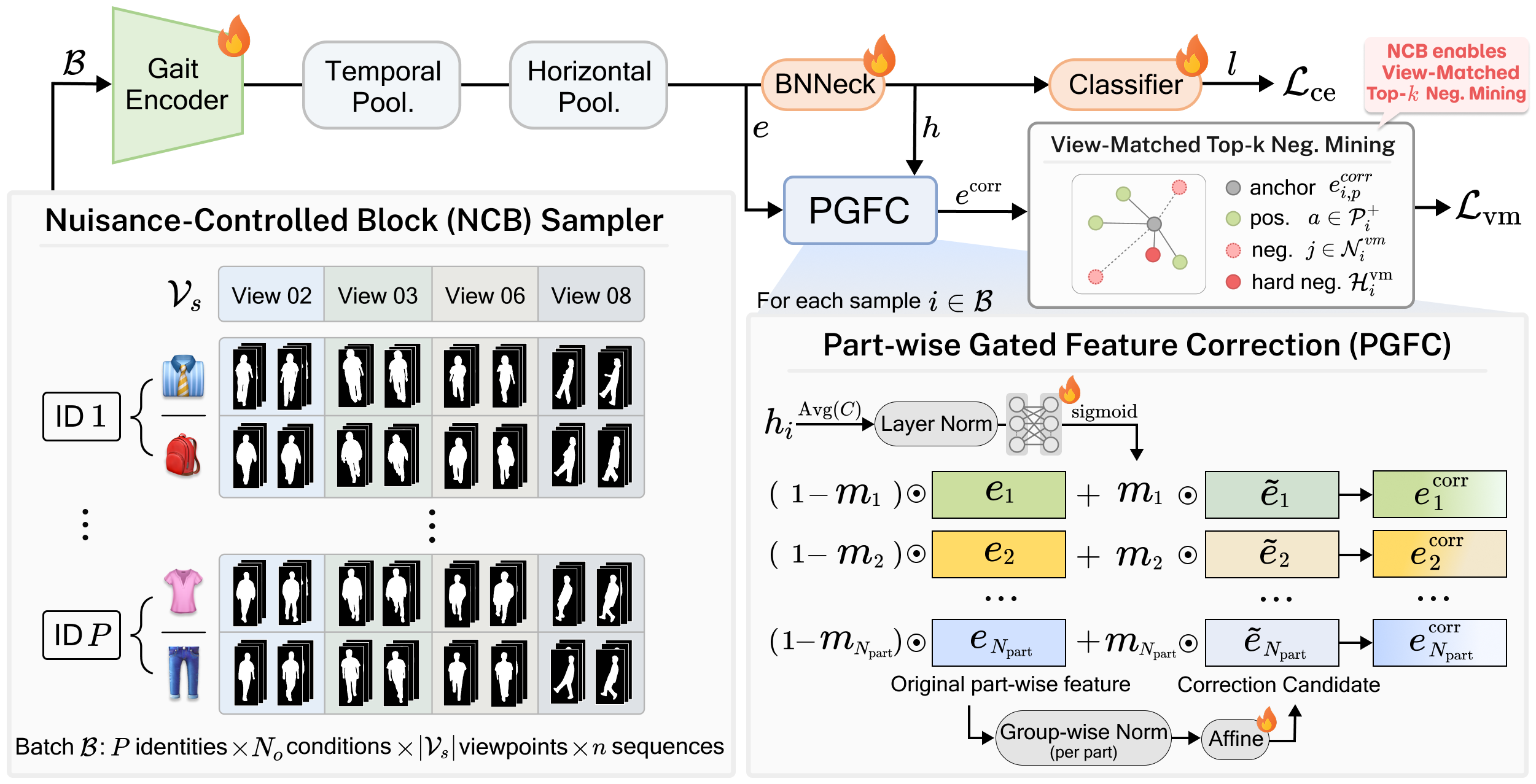}
\caption{
\textbf{Overview of the proposed framework.}
NCB constructs shared-viewpoint nuisance-condition blocks for controlled mini-batch supervision.
The gait encoder produces part-wise embeddings for identity classification and metric learning.
PGFC selectively corrects the part-wise metric embeddings using group-wise correction candidates and residual gates.
View-Matched Top-\texorpdfstring{$k$}{k} Negative Mining selects hard negatives under matched viewpoints in the corrected metric space, and the resulting negatives are used for part-wise metric learning.
}
\label{fig:framework_overview}
\end{figure*}

We argue that robust cloth-changing gait recognition should control nuisance relations during training.
We propose a nuisance-controlled learning framework with three components.
First, the \emph{Nuisance-Controlled Block Sampler} (NCB) preserves the PK budget while organizing samples into shared-viewpoint nuisance-condition blocks, providing viewpoint-controlled cross-condition positives and same-viewpoint negatives.
Second, \emph{Part-wise Gated Feature Correction} (PGFC) selectively corrects residual nuisance-sensitive statistics in sample-group-part subspaces through part-wise residual gates.
Finally, \emph{View-Matched Top-\(k\) Negative Mining} selects hard negatives under matched viewpoints in the PGFC-corrected metric space, so that negative selection and metric optimization use the same geometry.
Fig.~\ref{fig:framework_overview} summarizes the framework.

In the primary formulation, nuisance-condition labels are used only to construct NCB blocks, while viewpoint labels are used by NCB and View-Matched mining; neither is a prediction target, and no nuisance metadata are required at inference.
We further evaluate whether these training-time relations can be obtained from partially annotated or automatically recovered groups, rather than manual semantic nuisance annotations.

Experiments on CCPG~\cite{li2023ccpg} demonstrate consistent improvements across multiple silhouette-based backbones.
With DeepGaitV2~\cite{fan2025opengait}, our method improves mean Rank-1 accuracy from 83.0\% to 86.8\% under the gait protocol and from 93.9\% to 95.6\% under the ReID protocol, together with gains in mAP and mINP.
Additional experiments on CASIA-B*~\cite{yu2006framework,Liang2022GaitEdgeBP} and SUSTech1K~\cite{shen2023lidargait} further show consistent improvements across datasets and gait-recognition backbones.
Robustness experiments show that automatically recovered nuisance relations can retain substantial gains when manual nuisance annotations are incomplete or unavailable.
NCB and View-Matched Top-\(k\) Negative Mining add no inference-time computation, while PGFC introduces only lightweight parameter and latency overhead.

Our contributions are summarized as follows:
\begin{itemize}
\item We identify nuisance-entangled metric supervision as a limitation of identity-balanced PK sampling in cloth-changing multi-view gait recognition.
\item We propose NCB for constructing nuisance-controlled mini-batches and PGFC for selectively correcting nuisance-sensitive part-wise feature statistics.
\item We introduce View-Matched Top-\(k\) Negative Mining, which selects hard negatives under matched viewpoints in the corrected metric space.
\item 
We demonstrate consistent improvements in identification and ranked-retrieval performance across CCPG, CASIA-B*, and SUSTech1K with lightweight model overhead, together with robustness under limited or automatically recovered nuisance metadata.
\end{itemize}

\section{Related Work}
\label{sec:related-works}

\noindent\textbf{Gait recognition under clothing and viewpoint variations.}
Gait recognition has been studied with RGB videos~\cite{jin2025denoisinggait}, silhouettes or gait-energy images~\cite{han2006individual,chao2022gaitset,fan2020gaitpart}, skeletons/keypoints~\cite{fan2024skeletongait,ko2026tfdgait,song2026frequency}, point clouds~\cite{shen2023lidargait}, multimodal inputs~\cite{peng2024bifusion,zheng2024XGait,jin2025multigait,lu2026walking,wang2026mmgait}, synthetic data~\cite{zhang2023versatilegait}, and large-vision-model-derived representations~\cite{ye2024biggait}.
Silhouette-based approaches remain attractive for long-distance recognition because they suppress RGB appearance shortcuts, with representative methods using set-based, part-based, global-local, and stronger backbone designs~\cite{chao2022gaitset,fan2020gaitpart,lin2022gaitgl,fan2023opengait,fan2025opengait}.
However, clothing, carrying conditions, and viewpoint changes still distort silhouette contours and motion patterns~\cite{yu2006framework,li2023ccpg,dong2024hybridgait,cai2026barbiegait}.
Prior robustness approaches include invariant template learning~\cite{huang2025learning}, causal modeling~\cite{dou2023gaitgci,xiong2024causality,wang2025gaitc}, meta-adaptive, progressive, or complementary learning~\cite{dou2022metagait,dou2024clash,dou2024gaitmpl}, language or vision-language priors~\cite{yang2025bridging,huang2026vocabulary}, and generative models~\cite{xiong2026gait}.
In contrast, we focus on controlling nuisance relations in metric supervision and selectively correcting nuisance-sensitive part-wise feature statistics.

\smallskip
\noindent\textbf{Metric learning, batch sampling, and hard negative mining.}
Gait recognition and person re-identification commonly use identity-balanced PK sampling with triplet-based metric learning~\cite{fan2023opengait,fan2025opengait,hermans2017defense}.
Hard positive and negative mining is widely used to construct informative triplets~\cite{schroff2015facenet,hermans2017defense},
while hard-identity batch construction has also been explored through global hard-identity sampling~\cite{zhang2019ghis} and graph-based sampling~\cite{liao2021graphsb}.
Distance-aware sampling, gait-specific metric losses, and strong retrieval baselines have also been studied~\cite{wu2017sampling,luo2019bagtricks,yu2022generalized}.
These approaches generally define hard examples primarily through identity labels and embedding distances, without explicitly controlling whether the apparent difficulty arises from nuisance mismatch.
In multi-view cloth-changing gait recognition, a close negative may reflect viewpoint-induced silhouette similarity or clothing/carrying-related contour changes rather than identity ambiguity~\cite{habib2024watch,li2023ccpg,yu2006framework}.
Likewise, same-identity positives can simultaneously vary in both nuisance condition and viewpoint.
Our NCB sampler explicitly organizes such positive and negative relations, while View-Matched Top-\(k\) Negative Mining selects hard negatives under matched viewpoints.

\smallskip
\noindent\textbf{Normalization and feature correction for retrieval embeddings.}
Retrieval-oriented gait and person re-identification models often combine metric learning with identity classification, where normalization necks stabilize optimization and separate classification-oriented features from retrieval embeddings~\cite{luo2019bagtricks}.
General normalization layers, including batch, instance, layer, and group normalization, control feature statistics at different granularities~\cite{ioffe2015batchnorm,ba2016layernorm,ulyanov2017instance,wu2018group}.
However, standard normalization applies a fixed normalization structure, whereas nuisance effects in part-wise gait representations can influence body parts and channel subspaces unevenly.
PGFC instead computes sample-specific group-part statistics and uses a part-wise residual gate to selectively interpolate between the original embedding and its correction candidate.

\section{Method}
\label{sec:method}

% =========================================================
% 3.1 Problem Setup
% =========================================================

\subsection{Problem Setup and Baseline Gait Pipeline}
\label{sec:problem_setup}

We consider silhouette-based gait recognition under nuisance variations across
CCPG~\cite{li2023ccpg},
CASIA-B*~\cite{yu2006framework,Liang2022GaitEdgeBP},
and SUSTech1K~\cite{shen2023lidargait}.
Each training sample is denoted by
\((\mathcal{S}_i,y_i,o_i,v_i)\), where
\(\mathcal{S}_i\) is a silhouette sequence,
\(y_i\) is the identity label,
\(o_i\) is a dataset-specific nuisance-condition label,
and \(v_i\) is the viewpoint label.
The semantics of \(o_i\) differ slightly across datasets:
on CCPG, it represents the outfit/carrying condition used to distinguish appearance-condition blocks;
on CASIA-B*, it corresponds to the sequence covariate condition such as normal walking, carrying a bag, or clothing change;
and on SUSTech1K, it denotes the corresponding dataset-specific covariate sequence condition.
Our formulation therefore uses \(o_i\) generically as the nuisance condition used for controlled batch construction rather than as a prediction target.

\smallskip
\noindent\textbf{Embedding interface.}
We build on a general silhouette-based gait recognition pipeline that maps a silhouette sequence to a part-wise embedding.
We denote this baseline embedding pipeline by \(f(\cdot)\).
For a mini-batch of size \(B\), the resulting embeddings are
\begin{equation}
e_i=f(\mathcal{S}_i)\in\mathbb{R}^{C\times N_{\mathrm{part}}},
\quad
e=[e_i]_{i=1}^{B}
\in\mathbb{R}^{B\times C\times N_{\mathrm{part}}},
\label{eq:embedding}
\end{equation}
where \(C\) is the channel dimension and \(N_{\mathrm{part}}\) is the number of horizontal body parts.
Here, \(f\) includes the gait encoder and the baseline-specific temporal aggregation, part-wise pooling, and projection modules that produce \(e_i\).

This notation provides a model-agnostic interface for our method.
For OpenGait-style baselines such as GaitBase~\cite{fan2023opengait} and DeepGaitV2~\cite{fan2025opengait}, \(e\) is produced after the gait encoder, temporal pooling, horizontal pooling, and SeparateFCs.
For other baselines such as GaitSet~\cite{chao2022gaitset} or GaitPart~\cite{fan2020gaitpart}, \(e\) denotes the corresponding part-wise embedding produced by their own aggregation pipeline.
Although \(e_i\) contains identity-related gait cues, it can also preserve nuisance-dependent statistics caused by clothing, viewpoint, carrying conditions, or part-level silhouette distortion.
Our method addresses these nuisance effects at three complementary stages:
NCB controls the relations formed within each mini-batch,
PGFC selectively corrects residual nuisance-sensitive feature statistics,
and View-Matched Top-\(k\) Negative Mining controls which negatives are used for metric supervision.

\smallskip
\noindent\textbf{Training branches.}
We retain the baseline identity-classification and metric-learning branches.
For a common BNNeck-based classification interface,
\begin{equation}
h_i=\operatorname{BNNeck}(e_i),
\qquad
\ell_i=\operatorname{Classifier}(h_i),
\label{eq:classification}
\end{equation}
where the cross-entropy loss \(\mathcal{L}_{\mathrm{ce}}\) is applied to \(\ell_i\).
For metric learning, the pre-BN embedding \(e_i\) serves as the part-wise metric representation.
Our framework preserves this two-branch structure:
PGFC modifies the metric representation, while View-Matched Top-\(k\) Negative Mining modifies negative selection for the metric objective.
For backbones without this exact interface, we retain the corresponding baseline classification branch and use its classification-context feature for PGFC.

\smallskip
\noindent\textbf{PK sampling and nuisance-entangled supervision.}
A standard PK sampler constructs a mini-batch set \(\mathcal{B}\) by selecting \(P\) identities and drawing \(K\) sequences per identity:
\begin{equation}
\mathcal{B}
=
\bigcup_{m=1}^{P}
\mathcal{B}_m,
\qquad
|\mathcal{B}_m|=K,
\qquad
B=|\mathcal{B}|=PK.
\label{eq:pk_sampling}
\end{equation}
Here, \(\mathcal{B}_m\) denotes the subset of samples from the \(m\)-th selected identity.
Although PK sampling balances identity labels, it does not control nuisance-condition or viewpoint relations inside the mini-batch.
Thus, same-identity positives may simultaneously differ in both nuisance condition and viewpoint, while different-identity negatives may be compared under unmatched viewpoints.
This creates nuisance-entangled supervision: the model is asked to learn identity-discriminative gait cues, but the sampled relations do not explicitly separate identity variation from nuisance variation.
To address this issue, we introduce three components:
NCB for nuisance-controlled batch construction,
PGFC for part-wise correction of residual nuisance statistics,
and View-Matched Top-\(k\) Negative Mining for viewpoint-controlled hard-negative selection.

% =========================================================
% 3.2 NCB
% =========================================================

\subsection{Nuisance-Controlled Block (NCB) Sampler}
\label{sec:ncb}

The Nuisance-Controlled Block Sampler is motivated by the observation that robustness to nuisance-condition changes is difficult to learn when condition and viewpoint variations are entangled within positive pairs.
Instead of changing identity labels or the loss formulation, NCB changes only the mini-batch composition so that nuisance-condition and viewpoint relations are more explicitly organized.

Let \(\mathcal{V}\) be the set of training viewpoints, and let \(\mathcal{V}_s\subseteq\mathcal{V}\) denote the shared viewpoints selected across all identity--condition blocks in a mini-batch.
For a complete NCB block, the per-identity sample budget is decomposed as
\begin{equation}
K=N_o|\mathcal{V}_s|n,
\label{eq:ncb_decomposition}
\end{equation}
where \(N_o\) is the number of selected nuisance-condition blocks and \(n\) is the number of sequences sampled for each condition--viewpoint pair.
On CCPG, these blocks correspond to outfit/carrying conditions.
For example, our default CCPG configuration uses two condition blocks (\(N_o=2\)), four shared viewpoints (\(|\mathcal{V}_s|=4\)), and two sequences per condition--viewpoint pair (\(n=2\)).
On CASIA-B* and SUSTech1K, the same construction is applied using the corresponding dataset-specific covariate sequence conditions.

At each iteration, NCB samples \(P\) identities and selects \(N_o\) condition blocks for each identity.
NCB computes the viewpoint intersection \(\mathcal{V}_{\cap}\) across all selected identity--condition blocks.
If \(|\mathcal{V}_{\cap}|\ge|\mathcal{V}_s|\), NCB samples \(|\mathcal{V}_s|\) viewpoints from it.
Otherwise, it forms a partial controlled block from available common viewpoints and fills the rest by PK sampling; an empty intersection yields full PK fallback.
The full sampling procedure, including these fallback cases, is detailed in Appendix~\ref{app:ncb_details}.
For a complete block, NCB samples $n$ sequences for every selected condition and viewpoint $v \in \mathcal{V}_s$ for each identity.
Thus, each identity still contributes \(K\) sequences, preserving the original identity-balanced PK budget.

Importantly, positive and negative pairs remain defined by identity labels.
NCB does not introduce nuisance-condition or viewpoint prediction losses.
Instead, it increases the availability of controlled pair relations.
For two samples under different nuisance conditions but the same viewpoint, NCB provides viewpoint-controlled cross-condition positives:
\begin{equation}
y_i=y_j,
\qquad
o_i\ne o_j,
\qquad
v_i=v_j.
\label{eq:view_controlled_positive}
\end{equation}
On CCPG, this relation corresponds directly to a viewpoint-controlled cross-outfit positive.
NCB also increases the availability of same-viewpoint negatives:
\begin{equation}
y_i\ne y_j,
\qquad
v_i=v_j,
\label{eq:same_view_negative}
\end{equation}
which prevent identity discrimination from relying primarily on viewpoint mismatch.
In this way, NCB converts a randomly nuisance-entangled PK batch into a more controlled supervision structure while retaining the original identity-based learning objective.

% =========================================================
% 3.3 PGFC
% =========================================================

\subsection{Part-wise Gated Feature Correction (PGFC)}
\label{sec:pgfc}

NCB controls nuisance relations within each mini-batch, but the resulting gait embedding may still retain nuisance-dependent feature statistics.
Clothing, carrying conditions, viewpoint changes, and silhouette distortions can affect horizontal body parts unevenly, while their effects within each part may also vary across feature channels.
Uniformly correcting the entire embedding may therefore suppress useful identity cues.
PGFC instead constructs a sample-specific correction candidate within each channel-group and body-part subspace and adaptively interpolates between the original feature and this candidate using a part-wise gate.

\smallskip
\noindent\textbf{Group-wise correction candidate.}
Given \(e\in\mathbb{R}^{B\times C\times N_{\mathrm{part}}}\), we divide the channel dimension into \(G\) groups of size \(C_g=C/G\).
Let \(e_{i,g,:,p}\in\mathbb{R}^{C_g}\) denote the \(g\)-th channel group of body part \(p\).
For each sample, group, and body part, PGFC normalizes the channel subspace and applies learnable group-part affine parameters:
\begin{equation}
\tilde{e}_{i,g,:,p}
=
\gamma_{g,p}\,
\operatorname{Norm}\!\left(e_{i,g,:,p}\right)
+
\beta_{g,p}.
\label{eq:pgfc_candidate}
\end{equation}
The resulting groups are reassembled along the channel dimension to form
\(\tilde{e}_i\in\mathbb{R}^{C\times N_{\mathrm{part}}}\).
Each sample--group--part subspace is normalized independently, avoiding the mixing of statistics across different samples.
The exact normalization, variance stabilization, and affine formulation are provided in Appendix~\ref{app:pgfc_details}.

\smallskip
\noindent\textbf{Part-wise residual gating.}
Directly replacing the original embedding with the correction candidate may remove useful identity cues.
PGFC therefore estimates a sample-specific gate for each body part to determine how much correction to apply.
Using the stop-gradient classification-context feature \(h_i\) as context,
\begin{equation}
m_i
=
g_{\max}(t)\,
\operatorname{sigmoid}\!\left(
W_{\mathrm{gate}}
\operatorname{LN}\!\left(
\operatorname{Avg}_{C}
\bigl(\operatorname{sg}(h_i)\bigr)
\right)
+
b_{\mathrm{gate}}
\right),
\label{eq:pgfc_gate}
\end{equation}
where
\(m_i\in\mathbb{R}^{N_{\mathrm{part}}}\){ is the part-wise gate of each identity \(i\), \(\operatorname{sg}(\cdot)\) denotes stop-gradient, and \(g_{\max}(t)\) controls the maximum correction strength.

The corrected metric embedding is obtained by part-wise residual interpolation:
\begin{equation}
e^{\mathrm{corr}}_{i,p}
=
(1-m_{i,p})e_{i,p}
+
m_{i,p}\tilde{e}_{i,p},
\quad
p=1,\ldots,N_{\mathrm{part}}.
\label{eq:pgfc_output}
\end{equation}
A small gate preserves the original feature, whereas a larger gate places more weight on the correction candidate.
The resulting corrected embedding
\(e^{\mathrm{corr}}\in
\mathbb{R}^{B\times C\times N_{\mathrm{part}}}\)
is subsequently used for negative selection, metric learning, and retrieval.

% =========================================================
% 3.4 VM
% =========================================================

\subsection{View-Matched Top-\texorpdfstring{$k$}{k} Negative Mining}
\label{sec:vm_mining}

Although NCB increases the availability of same-viewpoint negatives, standard hard-negative mining selects negatives according to embedding distance without explicitly controlling viewpoint.
A negative can therefore appear hard partly because of viewpoint-induced feature variation rather than identity ambiguity.
We instead restrict negative candidates to matched viewpoints and perform hard-negative selection in the same corrected metric space used for subsequent metric optimization.

\smallskip
\noindent\textbf{View-matched negative candidates.}
For anchor \(i\), the standard identity-based positive set and our view-matched negative candidate set are
\begin{equation}
\begin{aligned}
\mathcal{P}^{+}_i
&=
\left\{
a\in\mathcal{B}
\mid
y_a=y_i,\;a\neq i
\right\},
\\
\mathcal{N}^{\mathrm{vm}}_i
&=
\left\{
j\in\mathcal{B}
\mid
y_j\neq y_i,\;v_j=v_i
\right\}.
\end{aligned}
\label{eq:vm_sets}
\end{equation}
Thus, the positive definition remains unchanged from standard identity-based metric learning; only the negative candidate pool is constrained by viewpoint.

\smallskip
\noindent\textbf{Sample-level hard-negative selection.}
For the full framework, we first compute the part-wise Euclidean distance in the corrected metric space,
\begin{equation}
d_p(i,j)
=
\left\|
e^{\mathrm{corr}}_{i,p}
-
e^{\mathrm{corr}}_{j,p}
\right\|_2,
\label{eq:vm_part_distance}
\end{equation}
and average it across body parts to obtain a sample-level distance:
\begin{equation}
\bar d(i,j)
=
\frac{1}{N_{\mathrm{part}}}
\sum_{p=1}^{N_{\mathrm{part}}}
d_p(i,j).
\label{eq:vm_distance}
\end{equation}
For each anchor \(i\), we define
\(\mathcal{H}^{\mathrm{vm}}_i
\subseteq
\mathcal{N}^{\mathrm{vm}}_i\)
as the \(k\) candidates with the smallest values of
\(\bar d(i,j)\).
Importantly, this selection is performed only once at the sample level.
The same selected negative indices
\(\mathcal{H}^{\mathrm{vm}}_i\)
are then shared across all body parts.
If no view-matched candidate exists for an anchor, we fall back to the standard different-identity negative pool.
Exact selection and fallback details are provided in Appendix~\ref{app:vm_details}.

\smallskip
\noindent\textbf{Part-wise metric objective.}
Although negative indices are selected at the sample level, metric optimization remains part-wise.
For anchor \(i\), positive \(a\in\mathcal{P}_i^+\), selected negative
\(j\in\mathcal{H}^{\mathrm{vm}}_i\), and body part \(p\), the corresponding triplet hinge term is
\begin{equation}
s_p(i,a,j)
=
\left[
% m
\alpha
+
d_p(i,a)
-
d_p(i,j)
\right]_+,
\label{eq:vm_hinge}
\end{equation}
% where \(m\) is the triplet margin.
where \(\alpha\) is the triplet margin.
Let \(\ell_p^{\mathrm{vm}}\) denote the baseline-style reduction of these active hinge terms for body part \(p\).
The final view-matched metric loss averages the resulting part-wise losses:
\begin{equation}
\mathcal{L}_{\mathrm{vm}}
=
\frac{1}{N_{\mathrm{part}}}
\sum_{p=1}^{N_{\mathrm{part}}}
\ell_p^{\mathrm{vm}}.
\label{eq:vm_loss}
\end{equation}
This preserves the baseline part-wise metric-learning structure while ensuring that negative selection is defined using the same corrected metric geometry used for optimization.
The exact active-triplet reduction is provided in Appendix~\ref{app:loss_reduction}, and the complete training procedure is summarized in Algorithm~\ref{alg:framework_appendix} of Appendix~\ref{app:training_algorithm}.

% =========================================================
% 3.5 Training / Inference
% =========================================================

\subsection{Training and Inference}
\label{sec:training_inference}

The full framework is trained with identity classification and view-matched metric learning.
The cross-entropy loss is applied to the classifier logits \(\ell\), while
\(\mathcal{L}_{\mathrm{vm}}\) in Eq.~\ref{eq:vm_loss}
optimizes the corrected part-wise metric embedding.
The overall objective is
\begin{equation}
\mathcal{L}
=
\mathcal{L}_{\mathrm{ce}}
+
\mathcal{L}_{\mathrm{vm}}.
\label{eq:overall_loss}
\end{equation}
In the primary formulation, nuisance-condition labels \(o_i\) are used only by NCB, while viewpoint labels \(v_i\) are used by NCB and View-Matched Top-\(k\) Negative Mining.
Neither nuisance factor is used as a prediction target.
Sec.~\ref{sec:metadata_robustness} and Appendix~\ref{app:metadata_robustness} further examine cases in which these relations are only partially annotated or automatically recovered.

At inference time, NCB and View-Matched Top-\(k\) Negative Mining are not used.
For models equipped with PGFC, retrieval uses
\(e^{\mathrm{corr}}\);
variants without PGFC use the corresponding baseline metric embedding \(e\).
The exact part-wise retrieval distance is defined in Appendix~\ref{app:loss_reduction}.
No nuisance-condition or viewpoint metadata are required at inference.

\section{Experiments}
\label{sec:exp}

\begin{table*}[t!]
\centering
\caption{
Comparison on CCPG~\cite{li2023ccpg} using the Gait and ReID evaluation protocols.
All values are Rank-1 accuracy (\%).
CL, UP, DN, and BG denote full clothing change, upper-clothing change,
lower-clothing change, and bag/carrying condition, respectively.
Shaded rows denote our framework applied to the silhouette-based baseline.
Bold numbers indicate the best results within the standard silhouette-based group.
Reference methods with external or generative priors are reported for context
and excluded from the bold comparison.
}
\label{tab:CCPG_Results}
\scriptsize
\setlength{\tabcolsep}{8pt}
\renewcommand{\arraystretch}{1.05}
\resizebox{0.99\linewidth}{!}{
\begin{tabular}{llccccc ccccc}
\toprule
\multirow{2}{*}{Method} & \multirow{2}{*}{Venue}
& \multicolumn{5}{c}{Gait Evaluation Protocol}
& \multicolumn{5}{c}{ReID Evaluation Protocol} \\
\cmidrule(lr){3-7}
\cmidrule(lr){8-12}
& & CL & UP & DN & BG & Mean
& CL & UP & DN & BG & Mean \\
\midrule

\multicolumn{12}{l}{\textit{Standard silhouette-based baselines}} \\
\midrule

GaitSet~\cite{chao2022gaitset} & TPAMI'22
& 68.3 & 76.1 & 75.8 & 86.4 & 76.7
& 81.4 & 90.3 & 87.6 & 94.5 & 88.4 \\

\rowcolor{oursblue}
\quad + Ours & --
& 70.3 & 80.1 & 79.1 & 89.8 & \avggain{79.8}{3.1}
& 83.5 & 91.2 & 89.5 & 96.9 & \avggain{90.3}{1.9} \\

GaitPart~\cite{fan2020gaitpart} & CVPR'20
& 65.3 & 69.2 & 67.7 & 72.1 & 68.6
& 80.4 & 86.2 & 86.0 & 88.3 & 85.2 \\

\rowcolor{oursblue}
\quad + Ours$^{*}$ & --
& 64.7 & 73.1 & 72.1 & 76.3 & \avggain{71.6}{3.0}
& 80.2 & 89.2 & 88.3 & 90.4 & \avggain{87.0}{1.8} \\

GaitBase~\cite{fan2023opengait} & CVPR'23
& 72.1 & 75.2 & 76.2 & 78.9 & 75.6
& 88.7 & 92.4 & 92.6 & 93.7 & 91.9 \\

\rowcolor{oursblue}
\quad + Ours & --
& 74.4 & 79.8 & 81.1 & 85.2 & \avggain{80.1}{4.5}
& 90.5 & 94.1 & 93.7 & 95.6 & \avggain{93.5}{1.6} \\

DeepGaitV2~\cite{fan2025opengait} & TPAMI'25
& 77.0 & 84.6 & 79.9 & 90.4 & 83.0
& 90.3 & 96.8 & 91.1 & 97.5 & 93.9 \\

\rowcolor{oursblue}
\quad \textbf{+ Ours} & --
& \textbf{80.6} & \textbf{88.7} & \textbf{84.6} & \textbf{93.2}
& \boldavggain{86.8}{3.8}
& \textbf{92.8} & \textbf{97.7} & \textbf{94.1} & \textbf{97.7}
& \boldavggain{95.6}{1.7} \\

\midrule
\multicolumn{12}{l}{\textit{Reference methods with external or generative priors}} \\
\midrule

GaitLLM-10\ensuremath{^\dagger}~\cite{yang2025bridging} & CVPR'25
& 80.4 & 87.3 & 81.5 & 92.2 & 85.4
& 91.2 & 96.9 & 92.5 & 98.1 & 94.7 \\

\(\alpha\)-Gait-S\ensuremath{^\dagger}~\cite{huang2026vocabulary} & NeurIPS'25
& 82.8 & 89.0 & 84.6 & 92.7 & 87.3
& 92.0 & 98.1 & 93.4 & 96.9 & 95.1 \\

CoD\ensuremath{^{2\ddagger}}~\cite{xiong2026gait} & AAAI'26
& 80.1 & 86.9 & 81.6 & 90.9 & 84.8
& -- & -- & -- & -- & -- \\

\bottomrule
\end{tabular}
}

\vspace{2pt}
\begin{minipage}{0.98\linewidth}
\footnotesize
\ensuremath{^\dagger} denotes methods using an external pretrained LLM/VLM.
\ensuremath{^\ddagger} denotes a diffusion/generative-model-assisted method.
Ours$^{*}$ denotes the adaptation using NCB and View-Matched Top-\(k\) Negative Mining without PGFC,
whereas Ours denotes the full framework.
\end{minipage}
\end{table*}

\begin{table*}[t!]
\centering
\caption{
Evaluation on CASIA-B*~\cite{yu2006framework,Liang2022GaitEdgeBP}
and SUSTech1K~\cite{shen2023lidargait}.
All values are Rank-1 accuracy (\%), except SUSTech1K R-5.
NM, BG, CL, CR, UB, UN, OC, and NT denote normal, bag, clothing, carrying,
umbrella, uniform, occlusion, and night, respectively.
Shaded rows denote our framework applied to the corresponding baseline;
bold numbers indicate the best result in each column.
}
\label{tab:casiab_sustech_results}
\scriptsize
\setlength{\tabcolsep}{5.5pt}
\renewcommand{\arraystretch}{1.05}
\resizebox{0.99\linewidth}{!}{
\begin{tabular}{llccccccccccccc}
\toprule
\multirow{2}{*}{Model}
& \multirow{2}{*}{Venue}
& \multicolumn{3}{c}{CASIA-B*}
& \multicolumn{10}{c}{SUSTech1K} \\
\cmidrule(lr){3-5}
\cmidrule(lr){6-15}

& & NM & BG & CL
& NM & BG & CL & CR & UB & UN & OC & NT & R-1 & R-5 \\
\midrule

GaitSet~\cite{chao2022gaitset} & TPAMI'22
& 94.1 & 88.6 & 76.7
& 80.3 & 78.6 & 47.2 & 75.2
& 76.5 & 75.9 & 80.3 & 26.6
& 75.8 & 89.6 \\

\rowcolor{oursblue}
\quad + Ours & --
& 94.9 & 90.4 & 77.6
& 81.5 & 80.4 & 50.1 & 76.7
& 78.3 & 77.7 & 81.7 & 27.4
& \avggain{77.3}{1.5} & \avggain{90.4}{0.8} \\

GaitPart~\cite{fan2020gaitpart} & CVPR'20
& 94.6 & 88.6 & 76.3
& 74.3 & 72.4 & 42.6 & 69.1
& 68.1 & 69.0 & 70.4 & 21.7
& 69.2 & 86.1 \\

\rowcolor{oursblue}
\quad + Ours$^{*}$ & --
& 95.8 & 89.8 & 77.9
& 76.0 & 74.1 & 43.7 & 70.8
& 69.8 & 69.1 & 72.1 & 21.6
& \avggain{70.9}{1.7} & \avggain{87.0}{0.9} \\

GaitBase~\cite{fan2023opengait} & CVPR'23
& 96.3 & 91.7 & 77.4
& 82.6 & 79.2 & 46.1 & 77.1
& 79.0 & 77.5 & 83.1 & 27.5
& 77.5 & 90.3 \\

\rowcolor{oursblue}
\quad + Ours & --
& \textbf{96.5} & \textbf{92.5} & 78.1
& 84.4 & 80.3 & 49.7 & 78.1
& 81.1 & 79.8 & 84.5 & 26.5
& \avggain{78.7}{1.2} & \avggain{90.8}{0.5} \\

DeepGaitV2~\cite{fan2025opengait} & TPAMI'25
& 94.1 & 89.8 & 80.5
& 86.2 & 82.7 & 49.8 & 80.3
& 82.8 & 83.5 & 86.1 & 28.6
& 80.7 & 92.0 \\

\rowcolor{oursblue}
\quad + Ours & --
& 95.9 & 91.9 & \textbf{81.5}
& \textbf{88.7} & \textbf{83.7} & \textbf{52.4} & \textbf{81.1}
& \textbf{85.5} & \textbf{84.6} & \textbf{86.5} & \textbf{29.2}
& \boldavggain{82.0}{1.3}
& \boldavggain{92.3}{0.3} \\

\bottomrule
\end{tabular}
}

\vspace{2pt}
\begin{minipage}{0.98\linewidth}
\footnotesize
Ours$^{*}$ denotes NCB and View-Matched Top-\(k\) Negative Mining without PGFC,
whereas Ours denotes the full framework.
\end{minipage}
\end{table*}

\subsection{Experimental Setup}
\label{sec:experimental_setup}

\noindent\textbf{Datasets.}
We evaluate the proposed framework on CCPG~\cite{li2023ccpg},
CASIA-B*~\cite{yu2006framework,Liang2022GaitEdgeBP},
and SUSTech1K~\cite{shen2023lidargait}.
CCPG is our primary benchmark for cloth-changing gait recognition, with multiple clothing, carrying, and viewpoint variations.
CASIA-B* is a re-segmented version of CASIA-B using updated pedestrian tracking and segmentation, while SUSTech1K contains broader covariates including clothing, carrying, occlusion, and nighttime conditions.
These additional benchmarks evaluate whether our framework generalizes beyond CCPG.
Detailed evaluation protocols are provided in Appendix~\ref{app:evaluation_metrics}.

\smallskip
\noindent\textbf{Implementation details.}
All silhouette baselines in Tables~\ref{tab:CCPG_Results} and~\ref{tab:casiab_sustech_results}
are reproduced using the OpenGait implementations~\cite{fan2023opengait,fan2025opengait}
and the corresponding dataset protocols.
The training schedules are summarized in Appendix~\ref{app:training_details}.
Unless otherwise stated, we use triplet margin 0.2, classifier scale 16,
\(k=1\) for View-Matched Top-\(k\) Negative Mining, and \(G=4\) for PGFC.
For NCB, we use \(P=8\), \(K=16\), and
\((N_o,|\mathcal{V}_s|,n)=(2,4,2)\) on all three datasets.
On CASIA-B* and SUSTech1K, condition blocks are defined using the corresponding dataset-specific covariate sequence conditions.

\subsection{Experimental Results}
\label{sec:exp_results}

\noindent\textbf{CCPG.}
Table~\ref{tab:CCPG_Results} compares our method with recent gait recognition methods on CCPG~\cite{li2023ccpg}.
Our framework consistently improves the corresponding silhouette-based baselines.
For example, GaitSet improves from 76.7\% to 79.8\% Gait Rank-1, while GaitBase improves from 75.6\% to 80.1\%.
With DeepGaitV2~\cite{fan2025opengait}, the full framework improves
Gait Rank-1 from 83.0\% to 86.8\% and ReID Rank-1 from 93.9\% to 95.6\%,
together with gains in mAP and mINP.
DeepGaitV2 + Ours also remains competitive with recent high-performing reference methods while using only 8.446M parameters, of which PGFC adds 432.
Some reference methods rely on language/vision-language priors~\cite{yang2025bridging,huang2026vocabulary}
or discriminative--generative diffusion models~\cite{xiong2026gait};
therefore, these results are provided for context rather than as strictly matched comparisons.

\smallskip
\noindent\textbf{CASIA-B* and SUSTech1K.}
Table~\ref{tab:casiab_sustech_results} evaluates the framework beyond CCPG.
On CASIA-B*, all three conditions improve across all four backbones;
with DeepGaitV2, clothing-change Rank-1 increases from 80.5\% to 81.5\%.
On SUSTech1K, overall Rank-1 improves for every backbone,
with DeepGaitV2 increasing from 80.7\% to 82.0\% and the clothing condition from 49.8\% to 52.4\%.
These results support the applicability of nuisance-controlled learning across datasets and covariate conditions.

\smallskip
\noindent\textbf{Computational overhead.}
On CCPG with DeepGaitV2, NCB+VM changes training time by only \(-0.07\%\), within normal timing variation,
whereas the full framework increases it by 5.76\%.
NCB and VM are removed at inference, while PGFC adds only 432 parameters and 0.624 ms/sample.
Detailed measurements are provided in Appendix~\ref{app:computational_overhead}.

% =========================================================
% 5. Analysis and Ablation
% =========================================================

\section{Analysis and Ablation}
\label{sec:analysis_ablation}

% =========================================================
% 5.1 Component Ablation
% =========================================================

\subsection{Component Ablation}
\label{sec:component_ablation}

Table~\ref{tab:component_ablation} evaluates each component on CCPG~\cite{li2023ccpg} with DeepGaitV2~\cite{fan2025opengait}.
NCB improves all retrieval metrics over standard PK sampling, including mAP from 76.4\% to 77.6\% and mINP from 44.0\% to 46.2\%.
Adding VM gives a modest further gain, whereas PGFC provides a larger improvement.
Alternative mining strategies are examined in Appendix~\ref{app:alternative_sampling_mining}.

When PGFC is used, selecting negatives in the raw embedding and optimizing them after correction substantially degrades performance.
Selecting negatives directly in the corrected space instead gives the best overall results,
showing that negatives hard before correction need not remain informative in the metric space being optimized.
The full framework reaches 86.8\% Gait Rank-1, 95.6\% ReID Rank-1, 79.8\% mAP, and 47.9\% mINP.

\begin{table}[t]
\centering
\caption{
Component ablation on CCPG~\cite{li2023ccpg} with DeepGaitV2~\cite{fan2025opengait}.
NCB, VM, and PGFC denote the three proposed components.
VM Space denotes the embedding space used for negative selection.
}
\label{tab:component_ablation}
\small
\setlength{\tabcolsep}{3.5pt}
\renewcommand{\arraystretch}{1.08}
\resizebox{\linewidth}{!}{
\begin{tabular}{cccc|cccc}
\toprule
NCB & VM & PGFC & VM Space
& Gait R-1 & ReID R-1 & mAP & mINP \\
\midrule

-- & -- & -- & --
& 83.0 & 93.9 & 76.4 & 44.0 \\

\checkmark & -- & -- & --
& 84.3 & 94.1 & 77.6 & 46.2 \\

\checkmark & \checkmark & -- & Raw
& 84.3 & 94.3 & 77.8 & 46.5 \\

\checkmark & -- & \checkmark & --
& 86.6 & 95.0 & 79.0 & 47.1 \\

\checkmark & \checkmark & \checkmark & Raw
& 85.4 & 94.6 & 77.3 & 43.3 \\

\rowcolor{oursblue}
\checkmark & \checkmark & \checkmark & Corr.
& \textbf{86.8} & \textbf{95.6} & \textbf{79.8} & \textbf{47.9} \\
\bottomrule
\end{tabular}
}
\end{table}

% =========================================================
% 5.2 Analysis of NCB
% =========================================================

\subsection{Analysis of NCB}
\label{sec:ncb_analysis}

NCB is designed to control nuisance relations within identity-balanced mini-batches rather than merely increase nuisance diversity.
We compare its pairwise relation structure with standard PK sampling under the same \(P=8\), \(K=16\) budget.

\begin{table}[t]
\centering
\caption{
Mini-batch relation analysis on CCPG~\cite{li2023ccpg}, averaged over 1,000 iterations and three seeds.
SV-CO Pos. denotes same-identity, cross-outfit, same-viewpoint positives; Entangled/CO denotes viewpoint-entangled pairs among cross-outfit positives; SV Neg. denotes same-viewpoint negatives; and Valid Anchor denotes anchors having both an SV-CO positive and an SV negative.
}
\label{tab:ncb_relation}
\small
\setlength{\tabcolsep}{2pt}
\renewcommand{\arraystretch}{1.08}
\resizebox{\linewidth}{!}{
\begin{tabular}{lcccc}
\toprule
Sampler
& SV-CO Pos. \(\uparrow\)
& Entangled/CO \(\downarrow\)
& SV Neg. \(\uparrow\)
& Valid Anchor \(\uparrow\) \\
\midrule
Standard PK & 0.096 & 0.889 & 0.110 & 0.781 \\
NCB         & \textbf{0.133} & \textbf{0.750} & \textbf{0.250} & \textbf{1.000} \\
\bottomrule
\end{tabular}
}
\end{table}

As shown in Table~\ref{tab:ncb_relation}, NCB increases viewpoint-controlled cross-outfit positives from 0.096 to 0.133
while reducing viewpoint-entangled pairs among cross-outfit positives from 0.889 to 0.750.
The same-viewpoint negative ratio increases from 0.110 to 0.250,
and the Valid Anchor ratio from 0.781 to 1.000.
Thus, NCB provides a more controlled supervision structure without changing identity labels or the loss formulation.

NCB alone also improves mAP from 76.4\% to 77.6\% and mINP from 44.0\% to 46.2\%.
Further batch-composition, relation, and retrieval analyses are provided in
Appendices~\ref{app:ncb_ablation}, \ref{app:ncb_relation_full}, and~\ref{app:additional_retrieval}.

% =========================================================
% 5.3 Analysis of PGFC
% =========================================================

\subsection{Analysis of PGFC}
\label{sec:pgfc_analysis}

PGFC generates correction candidates in grouped channel subspaces and uses a part-wise gate to control the correction strength.

\smallskip
\noindent\textbf{Part-wise discrepancy and gate behavior.}
For each body part \(p\), we define
\(\mathbf{r}_p=e_{q,p}-e_{g,p}\) and
\(\hat{\mathbf{r}}_p=\mathbf{r}_p/\|\mathbf{r}_p\|_2\).
We use same-identity, same-viewpoint pairs under different appearance conditions, so this direction serves as an empirical proxy for appearance-induced feature variation.
We project the corrected discrepancy
\(\mathbf{r}^{\mathrm{corr}}_p=e^{\mathrm{corr}}_{q,p}-e^{\mathrm{corr}}_{g,p}\)
onto this direction as
\(\Delta_p=\langle\mathbf{r}^{\mathrm{corr}}_p,\hat{\mathbf{r}}_p\rangle\).
As shown on the left of Fig.~\ref{fig:pgfc_analysis},
PGFC reduces this discrepancy component, particularly around regions affected by clothing or bag changes.

The right of Fig.~\ref{fig:pgfc_analysis} shows that reliable body parts depend on the nuisance condition:
UP favors lower-body cues, whereas DN favors upper-body cues.
This supports part-wise adaptive rather than spatially uniform correction.

\smallskip
\noindent\textbf{Feature correction design.}
Table~\ref{tabNormGran} evaluates correction granularity and residual gating.
Part-wise normalization improves Rank-1 but treats all channels within each part uniformly,
whereas sample-group-part correction substantially improves retrieval metrics.
Adding the residual gate further improves Gait and ReID Rank-1 while retaining the mAP and mINP gains.
Overall, grouped correction and part-wise gating provide complementary benefits.

\begin{figure}[t]
    \centering
    \includegraphics[width=\columnwidth]{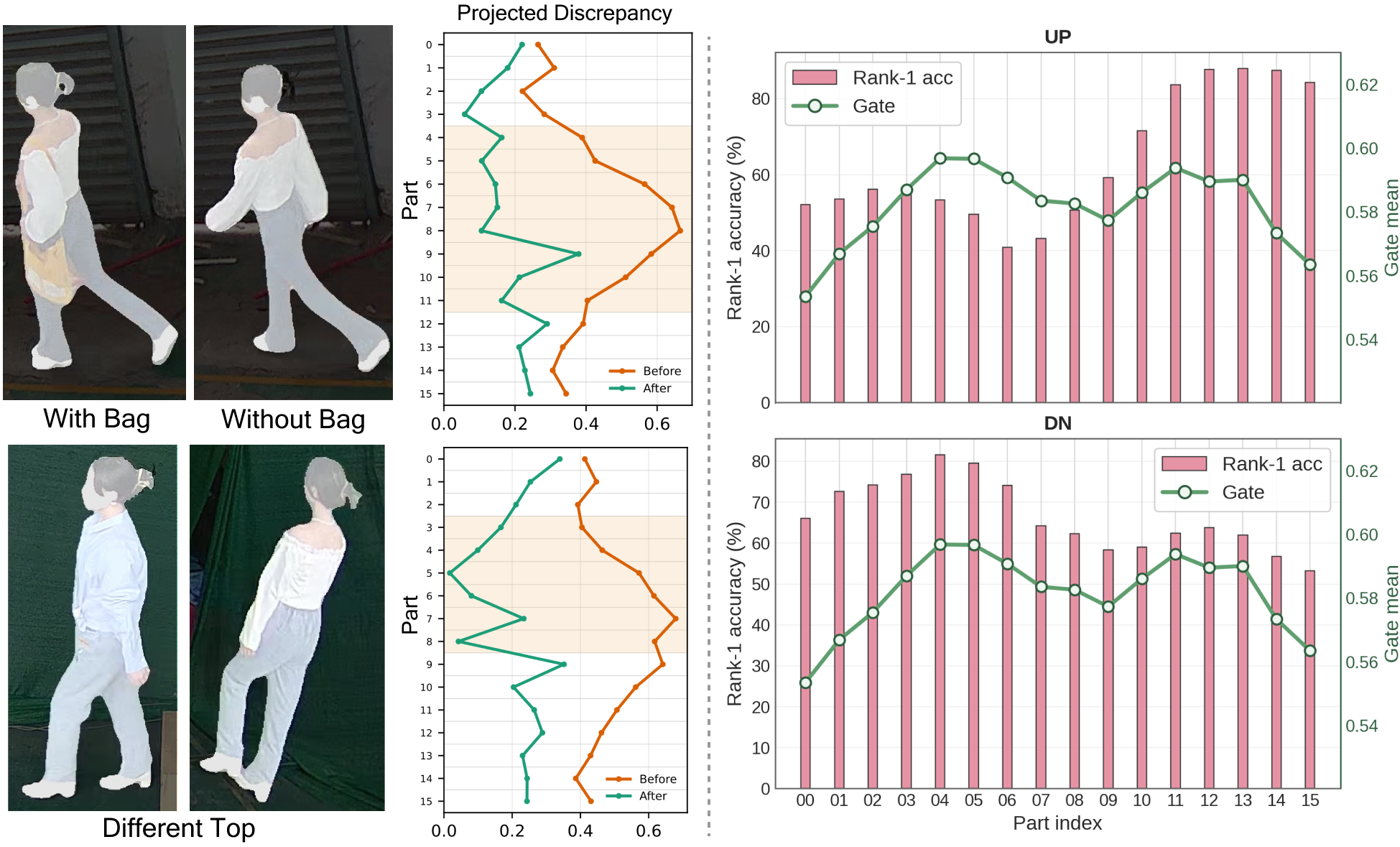}
    \caption{
    Left: Projected discrepancy for same-identity, same-viewpoint pairs under appearance changes.
    Right: Part-wise retrieval reliability on CCPG~\cite{li2023ccpg} under upper- (UP) and lower-clothing (DN) changes.
    Bars denote single-part Rank-1 accuracy and lines denote mean PGFC gate responses.
    RGB frames are shown only for visualization.
    }
    \label{fig:pgfc_analysis}
\end{figure}

\begin{table}[t]
\centering
\caption{
Ablation on feature correction design with DeepGaitV2~\cite{fan2025opengait} on CCPG~\cite{li2023ccpg}.
All variants use the same NCB sampler, VM, losses, and training schedule.
The baseline denotes NCB+VM without feature correction.
}
\label{tabNormGran}
\small
\setlength{\tabcolsep}{3.0pt}
\renewcommand{\arraystretch}{1.08}
\resizebox{\linewidth}{!}{
\begin{tabular}{lcc|cccc}
\toprule
Method & Norm. Scope & Gate & Gait & ReID & mAP & mINP \\
\midrule
NCB+VM & none & -- & 84.3 & 94.3 & 77.8 & 46.5 \\
Part-wise norm & sample-part & \checkmark & 85.8 & 95.1 & 78.1 & 46.4 \\
PGFC w/o gate & sample-group-part & -- & 86.3 & 94.9 & 79.7 & 47.9 \\
\rowcolor{oursblue}
PGFC & sample-group-part & \checkmark
& \textbf{86.8} & \textbf{95.6} & \textbf{79.8} & \textbf{47.9} \\
\bottomrule
\end{tabular}
}
\end{table}

% =========================================================
% 5.4 Robustness to Nuisance-Metadata Availability
% =========================================================

\subsection{Robustness to Nuisance-Metadata Availability}
\label{sec:metadata_robustness}

Our primary formulation uses viewpoint and nuisance-condition annotations to organize training relations.
We examine whether this requirement can be relaxed when these annotations are partial or unavailable.
On CCPG, pseudo-view groups are recovered from background RGB cues and pseudo-clothing groups from foreground cues using silhouette masks;
RGB is used only for this one-time preprocessing and never by the gait model.
The \(0\%\) setting uses no GT nuisance labels or GT class cardinalities, while partial settings align recovered groups using only the revealed labels.
Construction and alignment details are provided in Appendix~\ref{app:partial_metadata}.

\begin{table}[t]
\centering
\caption{
Effect of nuisance-annotation availability on CCPG~\cite{li2023ccpg} using the full DeepGaitV2 framework.
The \(0\%\) setting uses automatically recovered pseudo metadata, whereas \(100\%\) uses GT nuisance annotations.
}
\label{tab:partial_metadata}
\small
\setlength{\tabcolsep}{12.0pt}
\renewcommand{\arraystretch}{1.08}
\resizebox{\linewidth}{!}{
\begin{tabular}{lcccc}
\toprule
Metadata (\%) & Gait & ReID & mAP & mINP \\
\midrule
0 (pseudo) & 86.5 & 95.1 & 79.8 & 48.1 \\
25         & 86.0 & 95.2 & 79.0 & 46.9 \\
50         & 86.3 & 95.0 & 79.0 & 46.5 \\
75         & 86.2 & 95.0 & 79.5 & 48.1 \\
100 (GT)   & 86.8 & 95.6 & 79.8 & 47.9 \\
\bottomrule
\end{tabular}
}
\end{table}

Table~\ref{tab:partial_metadata} shows relatively stable performance across annotation budgets.
Notably, the \(0\%\) setting obtains 86.5\% Gait Rank-1 and 95.1\% ReID Rank-1, close to 86.8\% and 95.6\% with full GT annotations.
Rather than implying that pseudo labels are more accurate than GT labels, this result shows that automatically recovered nuisance groups can retain much of the benefit of nuisance-controlled learning.

As a harder silhouette-only stress test, we also evaluate GREW~\cite{zhu2021grew}, whose public release provides neither RGB observations nor the nuisance annotations required by the primary formulation.
Using approximate relations recovered from silhouettes and a frozen gait representation, our adaptation improves DeepGaitV2 Rank-1 from 78.1\% to 80.3\%.
Further robustness analyses, including corrupted metadata, non-discrete or unannotated viewpoints, and the full GREW construction,
are provided in Appendix~\ref{app:metadata_robustness}.

\section{Conclusion}
\label{sec:conclusion}

We presented a nuisance-controlled learning framework for robust cloth-changing gait recognition.
Our key observation is that standard identity-balanced PK sampling can provide nuisance-entangled supervision because it does not control nuisance-condition and viewpoint relations within a mini-batch.
To address this issue, NCB constructs shared-viewpoint nuisance-condition blocks, PGFC selectively corrects nuisance-sensitive part-wise feature statistics, and View-Matched Top-\(k\) Negative Mining selects hard negatives under matched viewpoints in the corrected metric space.
Experiments on CCPG~\cite{li2023ccpg}, CASIA-B*~\cite{yu2006framework,Liang2022GaitEdgeBP}, and SUSTech1K~\cite{shen2023lidargait} demonstrate consistent improvements across multiple silhouette-based architectures and datasets.
Additional robustness experiments show that the nuisance relations required during training can be approximated from automatically recovered groups when manual nuisance annotations are incomplete or unavailable.
The gains in mAP and mINP indicate improved ranked retrieval quality beyond top-1 identification accuracy, which is important for practical person search.
NCB and View-Matched Top-\(k\) Negative Mining add no inference-time computation, while PGFC introduces only 432 parameters and a small latency increase.
Our results suggest that robust gait representations can be improved by controlling nuisance relations during training and selectively correcting part-wise feature statistics without substantially increasing model complexity.

\clearpage

\section*{Acknowledgments}
This research was supported by the Global - Learning \& Academic research institution for Master's\textperiodcentered PhD students, and Postdocs (G-LAMP) Program of the National Research Foundation of Korea (NRF) grant funded by the Ministry of Education (No. RS-2025-25442252), and by an NRF grant funded by the Korean government (MSIT) (No. RS-2026-25499022). The authors also acknowledge support from the BK21 FOUR program through the Division of Artificial Intelligence \& Software, Ewha Womans University.

{
    \small
    \bibliographystyle{ieeenat_fullname}
    \bibliography{main}
}

\clearpage
\appendix

% Use clean appendix section titles in TOC
\makeatletter
\def\section{\@ifstar\wacvssect\wacvsection}
\def\subsection{\@ifstar\wacvssubsect\wacvsubsection}
\def\subsubsection{\@ifstar\wacvssubsubsect\wacvsubsubsection}

% Optional: print section numbers in headings as "A. Title"
\def\@seccntformat#1{\csname the#1\endcsname.\hspace{0.5em}}
\makeatother

% Re-enable appendix entries in TOC
\addtocontents{toc}{\protect\setcounter{tocdepth}{2}}
\setcounter{tocdepth}{2}

\renewcommand{\contentsname}{Appendix}

{\small
\tableofcontents
\thispagestyle{empty}
}

\section{Code and Reproducibility}
\label{app:code}

The source code for our framework is available at \url{https://github.com/egene-chung/NCGait}.
The code includes implementations of NCB, View-Matched Top-\(k\) Negative Mining, and PGFC, along with instructions for environment setup, dataset preparation, training, and evaluation.
The implementation supports reproduction of the main results reported in the paper and facilitates inspection of the proposed sampler, mining strategy, and feature correction module.

% =========================================================
% B. Implementation and Evaluation Details
% =========================================================

\section{Implementation and Evaluation Details}
\label{app:implementation}

% =========================================================
% B.1 Training Details
% =========================================================

\subsection{Training Details}
\label{app:training_details}

All experiments are conducted under the dataset evaluation protocols implemented in the OpenGait framework~\cite{fan2023opengait,fan2025opengait}.
We use OpenGait as the common codebase for reproducing silhouette baselines and for applying our framework to each baseline.
Table~\ref{tab:training_schedules} summarizes the training schedules used in our experiments.
Unless otherwise specified, the triplet margin is set to 0.2, the classifier scale is set to 16, and retrieval is performed using Euclidean distance.
{
We use 30-frame silhouette clips for CCPG~\cite{li2023ccpg} and CASIA-B*~\cite{yu2006framework,Liang2022GaitEdgeBP}, and 10-frame silhouette clips for SUSTech1K~\cite{shen2023lidargait}, with all silhouette frames resized to \(64\times44\).
}

\smallskip
\noindent\textbf{Hardware.}
All experiments on CCPG~\cite{li2023ccpg} were conducted using two NVIDIA RTX 4090 GPUs,
{
whereas experiments on CASIA-B*~\cite{yu2006framework,Liang2022GaitEdgeBP} and SUSTech1K~\cite{shen2023lidargait} were conducted using two NVIDIA RTX A6000 GPUs.
}

\begin{table}[t]
\centering
\caption{
Training schedules for reproduced silhouette baselines on CCPG~\cite{li2023ccpg}, CASIA-B*~\cite{yu2006framework,Liang2022GaitEdgeBP}, and SUSTech1K~\cite{shen2023lidargait}.
The same backbone-specific schedules are used across the evaluated datasets.
}
\label{tab:training_schedules}
\scriptsize
\setlength{\tabcolsep}{2pt}
\renewcommand{\arraystretch}{1.05}
\resizebox{\linewidth}{!}{
\begin{tabular}{lcccccl}
\toprule
Backbone & Iter. & Optim. & LR & Mom./$\beta_1$ & WD & Milestones \\
\midrule
GaitSet & 70K & SGD & 0.1 & 0.9 & $5\times10^{-4}$ & 20K, 40K, 50K, 60K \\
GaitPart & 120K & Adam & $1\times10^{-4}$ & 0.9 & 0 & 100K \\
GaitBase & 70K & SGD & 0.1 & 0.9 & $5\times10^{-4}$ & 20K, 40K, 50K, 60K \\
DeepGaitV2 & 70K & SGD & 0.1 & 0.9 & $5\times10^{-4}$ & 20K, 40K, 50K, 60K \\
\bottomrule
\end{tabular}
}
\vspace{2pt}

\begin{minipage}{\linewidth}
\footnotesize
\raggedright
\textit{Note.} Mom./$\beta_1$ denotes momentum for SGD and the first-moment coefficient for Adam; WD denotes weight decay.
\end{minipage}
\end{table}

% =========================================================
% B.2 NCB Sampling Details
% =========================================================

\subsection{NCB Sampling Details}
\label{app:ncb_details}

{
We use the same NCB sampling principle for CCPG~\cite{li2023ccpg}, CASIA-B*~\cite{yu2006framework,Liang2022GaitEdgeBP}, and SUSTech1K~\cite{shen2023lidargait}.
}
The per-identity sample budget is decomposed as
\begin{equation}
K=N_o|\mathcal{V}_s|n,
\label{eq:appendix_ncb_decomposition}
\end{equation}
where \(N_o\) denotes the number of selected condition blocks,
\(|\mathcal{V}_s|\) denotes the number of shared viewpoints,
and \(n\) denotes the number of sequences sampled for each selected
{condition--viewpoint pair}.

\smallskip
\noindent\textbf{Condition blocks.}
A condition block corresponds to an outfit/carrying condition on CCPG
and to a dataset-specific covariate sequence condition on CASIA-B* and SUSTech1K.
At each iteration, the sampler first samples \(P\) identities and selects \(N_o\) available condition blocks for each identity.
{NCB computes the intersection of viewpoints available across all selected identity--condition blocks in the mini-batch.}
When the intersection contains at least \(|\mathcal{V}_s|\) viewpoints, NCB randomly selects \(|\mathcal{V}_s|\) shared viewpoints from this intersection.
For every selected condition and
{shared viewpoint},
the sampler draws \(n\) sequences.
This preserves the identity-balanced PK budget while providing
{viewpoint-controlled cross-condition positives and same-viewpoint negatives.}

{
For all three datasets, we use \(P=8\), \(K=16\), and
\[
(N_o,|\mathcal{V}_s|,n)=(2,4,2).
\]
Thus, each complete identity block contains two nuisance-condition blocks observed over four shared viewpoints, with two sequences sampled for each condition--viewpoint pair.
}

{
\smallskip
\noindent\textbf{Fallback for insufficient shared viewpoints.}
The complete NCB construction is not always feasible because the selected condition blocks may not share the requested number of viewpoints.
{For mini-batch $\mathcal{B}$, let \(\mathcal{V}_{\cap}\) denote the intersection of viewpoints available across all selected identity--condition blocks in the mini-batch.}
If
{\(|\mathcal{V}_{\cap}|\ge|\mathcal{V}_s|\),}
we randomly select \(|\mathcal{V}_s|\) viewpoints from
{\(\mathcal{V}_{\cap}\)}
and construct a complete controlled block.
If
{\(0<|\mathcal{V}_{\cap}|<|\mathcal{V}_s|\),}
we use all viewpoints in
{\(\mathcal{V}_{\cap}\)
to construct a partial controlled block and fill the remaining slots using standard PK sampling.}
If
{\(\mathcal{V}_{\cap}=\emptyset\),
we fall back entirely to standard PK sampling for the mini-batch.}
This procedure preserves the fixed per-identity budget \(K\) without discarding identities while retaining any available nuisance-controlled relations.
}

% =========================================================
% B.3 PGFC Details
% =========================================================

\subsection{PGFC Details}
\label{app:pgfc_details}

{
\smallskip
\noindent\textbf{Exact group-wise correction.}
We provide the detailed formulation of the normalization operation summarized in Sec.~\ref{sec:pgfc}.
Given
\[
e\in\mathbb{R}^{B\times C\times N_{\mathrm{part}}},
\]
we divide the channel dimension into \(G\) groups and reshape the embedding as
}
\begin{equation}
{
u
\in
\mathbb{R}^{B\times G\times C_g\times N_{\mathrm{part}}},
\qquad
C_g=\frac{C}{G}.
}
\label{eq:appendix_pgfc_reshape}
\end{equation}

{
PGFC operates independently on each sample.
For sample \(i\), channel group \(g\), and body part \(p\), the group-channel mean and variance are
}
\begin{equation}
{
\begin{aligned}
\mu_{i,g,p}
&=
\frac{1}{C_g}
\sum_{c=1}^{C_g}
u_{i,g,c,p},
\\
\sigma^2_{i,g,p}
&=
\frac{1}{C_g}
\sum_{c=1}^{C_g}
\left(
u_{i,g,c,p}-\mu_{i,g,p}
\right)^2 .
\end{aligned}
}
\label{eq:appendix_pgfc_stats}
\end{equation}

{
The corresponding group-part feature is normalized as
}
\begin{equation}
{
\hat{u}_{i,g,c,p}
=
\frac{
u_{i,g,c,p}-\mu_{i,g,p}
}{
\sqrt{
\max(\sigma^2_{i,g,p},v_{\min})+\epsilon
}
}.
}
\label{eq:appendix_pgfc_norm}
\end{equation}
{
Here, \(v_{\min}\) is a variance floor and \(\epsilon\) is used for numerical stability.
Because the statistics are computed only over channels within each sample--group--part subspace, the operation does not mix statistics across different samples.
}

{
Finally, PGFC applies learnable group-part affine parameters:
}
\begin{equation}
{
\tilde{u}_{i,g,c,p}
=
\gamma_{g,p}\hat{u}_{i,g,c,p}
+
\beta_{g,p},
}
\label{eq:appendix_pgfc_affine}
\end{equation}
{
where
\(
\gamma,\beta
\in
\mathbb{R}^{1\times G\times1\times N_{\mathrm{part}}}.
\)
The resulting tensor \(\tilde{u}\) is reshaped back to
\(\tilde e\in\mathbb{R}^{B\times C\times N_{\mathrm{part}}}\),
which serves as the correction candidate used by the part-wise residual gate.
}

\smallskip
\noindent\textbf{Gate and implementation details.}
For PGFC, we use \(G=4\) channel groups with group-part affine parameters.
The normalization uses
\(\epsilon=10^{-4}\)
and variance floor
\(v_{\min}=10^{-4}\).
{
{The residual gate uses the stop-gradient classification-context feature described in Sec.~\ref{sec:problem_setup}. For backbones with an existing BNNeck, this is the original BNNeck feature; otherwise, we use the corresponding baseline classification-context feature.}
}
We initialize the gate bias to \(-4.0\) and linearly increase the gate upper bound from \(0.1\) to \(1.0\) over the first 5K iterations.
PGFC does not concatenate additional features, and therefore the retrieval embedding dimension remains unchanged.
For GaitPart~\cite{fan2020gaitpart}, PGFC is omitted due to its different part-wise feature interface.

% =========================================================
% B.4 VM Details
% =========================================================

\subsection[View-Matched Top-k Negative Mining Details]
{{View-Matched Top-}\texorpdfstring{$k$}{k} {Negative Mining Details}}
\label{app:vm_details}

{
View-Matched Top-\(k\) Negative Mining modifies only the negative selection of the standard identity-based triplet formulation.
For anchor \(i\in\mathcal{B}\), we define
}
\begin{equation}
{
\begin{aligned}
\mathcal{P}^{+}_i
&=
\{a\in\mathcal{B}\mid y_a=y_i,\;a\neq i\},
\\
\mathcal{N}^{\mathrm{vm}}_i
&=
\{j\in\mathcal{B}\mid y_j\neq y_i,\;v_j=v_i\}.
\end{aligned}
}
\label{eq:appendix_vm_sets}
\end{equation}
{
The positive set follows the standard identity-based definition, while only the negative candidate set is restricted by viewpoint.
}

\smallskip
\noindent{\textbf{Sample-level distance and negative selection.}}
{
For the full model, mining is performed using
\(e_i^{\mathrm{corr}}\in\mathbb{R}^{C\times N_{\mathrm{part}}}\).
For each body part,
}
\begin{equation}
{
d_p(i,j)
=
\left\|
e^{\mathrm{corr}}_{i,p}
-
e^{\mathrm{corr}}_{j,p}
\right\|_2 .
}
\label{eq:appendix_vm_part_distance}
\end{equation}

{
We average these part-wise distances to define the sample-level distance
}
\begin{equation}
{
\bar d(i,j)
=
\frac{1}{N_{\mathrm{part}}}
\sum_{p=1}^{N_{\mathrm{part}}}
d_p(i,j).
}
\label{eq:appendix_vm_sample_distance}
\end{equation}

{
The \(k\) closest view-matched negatives are selected once for each anchor:
}
\begin{equation}
{
\mathcal{H}^{\mathrm{vm}}_i
=
\operatorname*{arg\,topk}^{\mathrm{smallest}}_
{j\in\mathcal{N}^{\mathrm{vm}}_i}
\bar d(i,j).
}
\label{eq:appendix_vm_topk}
\end{equation}

{
Importantly, \(\mathcal{H}^{\mathrm{vm}}_i\) does not depend on the body-part index.
The negative indices are therefore selected once at the sample level and shared across all body parts.
The subsequent triplet loss remains part-wise, as detailed in Appendix~\ref{app:loss_reduction}.
This is the mining procedure used for the reported experiments.
For variants without PGFC, \(e_i\) is used in place of \(e_i^{\mathrm{corr}}\) in Eqs.~\ref{eq:appendix_vm_part_distance}--\ref{eq:appendix_vm_topk}.
}

{
\smallskip
\noindent\textbf{Empty-candidate fallback.}
If
\(\mathcal{N}^{\mathrm{vm}}_i=\emptyset\),
we fall back to the standard different-identity candidate pool
\[
\mathcal{N}^{\mathrm{all}}_i
=
\{j\in\mathcal{B}\mid y_j\neq y_i\},
\]
and apply the same Top-\(k\) selection using \(\bar d(i,j)\).
The fallback prevents anchors with no available same-viewpoint negative from being discarded.
}

% =========================================================
% B.5 Algorithm
% =========================================================

\subsection{Overall Training Algorithm}
\label{app:training_algorithm}

{
Algorithm~\ref{alg:framework_appendix} summarizes the complete training procedure.
It makes explicit the order of NCB sampling, baseline embedding extraction, PGFC correction, sample-level VM selection, and part-wise metric optimization.
}

\begin{algorithm}[t]
\caption{{Nuisance-Controlled Training Procedure}}
\label{alg:framework_appendix}
\footnotesize
\begin{algorithmic}[1]

\Require
{\(P\): identities per batch;
\(K\): sequences per identity;
\(N_o\): condition blocks per identity;
\(|\mathcal{V}_s|\): target number of shared viewpoints;
\(n\): sequences per condition--viewpoint pair;
\(k\): negatives per anchor;
\(K=N_o|\mathcal{V}_s|n\)}

\For{{each training iteration}}

    \Statex {\textbf{Nuisance-Controlled Block Sampling}}
    \State {Sample \(P\) identities and initialize \(\mathcal{B}\leftarrow\emptyset\)}

    {\For{each selected identity $i$}
        \State Select $N_o$ condition blocks for identity $i$
    \EndFor
    
    \State Compute the common-viewpoint set $\mathcal{V}_{\cap}$
    across all selected identity--condition blocks
    
    \If{$|\mathcal{V}_{\cap}| \ge |\mathcal{V}_s|$}
        \State Randomly select $\mathcal{V}_s \subseteq \mathcal{V}_{\cap}$,
        with $|\mathcal{V}_s|$ viewpoints
        \For{each selected identity $i$}
            \State Sample $n$ sequences per selected condition--viewpoint pair
            \State Add the $K$ sampled sequences for identity $i$ to $\mathcal{B}$
        \EndFor
    \ElsIf{$|\mathcal{V}_{\cap}| > 0$}
        \For{each selected identity $i$}
            \State Use all viewpoints in $\mathcal{V}_{\cap}$ to form a partial controlled block
            \State Fill the remaining slots using standard PK sampling
            \State Add the $K$ sampled sequences for identity $i$ to $\mathcal{B}$
        \EndFor
    \Else
        \For{each selected identity $i$}
            \State Sample $K$ sequences using standard PK sampling
            \State Add the $K$ sampled sequences for identity $i$ to $\mathcal{B}$
        \EndFor
    \EndIf}

    \Statex {\textbf{Baseline Gait Pipeline}}
    \State {Extract part-wise embeddings
    \(e_i\leftarrow f(\mathcal{S}_i)\) for all \(i\in\mathcal{B}\)}
    \State {Compute classification-context features \(h\) and identity logits \(\ell\)}

    \Statex {\textbf{Part-wise Gated Feature Correction}}
    \State {Construct group-part correction candidate \(\tilde e\) from \(e\)}
    \State {Estimate part-wise gate \(m\) from stop-gradient context \(h\)}
    \State {Compute
    \(e^{\mathrm{corr}}\leftarrow(1-m)\odot e+m\odot\tilde e\)}

    \Statex {\textbf{View-Matched Top-\(k\) Negative Mining}}
    \State {Compute sample-level distances
    \(\bar d(i,j)=N_{\mathrm{part}}^{-1}
    \sum_p\|e^{\mathrm{corr}}_{i,p}-e^{\mathrm{corr}}_{j,p}\|_2\)}

    \For{{each anchor \(i\in\mathcal{B}\)}}

        \State {
        \(\mathcal{N}^{\mathrm{vm}}_i
        \leftarrow
        \{j\in\mathcal{B}:y_j\neq y_i,\;v_j=v_i\}\)}

        \If{{\(\mathcal{N}^{\mathrm{vm}}_i=\emptyset\)}}
            \State {
            \(\mathcal{N}^{\mathrm{vm}}_i
            \leftarrow
            \{j\in\mathcal{B}:y_j\neq y_i\}\)}
        \EndIf

        \State {
        \(\mathcal{H}^{\mathrm{vm}}_i
        \leftarrow
        \operatorname*{arg\,topk}^{\mathrm{smallest}}_
        {j\in\mathcal{N}^{\mathrm{vm}}_i}
        \bar d(i,j)\)}

    \EndFor

    \State {Share \(\mathcal{H}^{\mathrm{vm}}_i\) across all body parts}

    \Statex {\textbf{Optimization}}
    \State {Compute the part-wise view-matched triplet loss
    \(\mathcal{L}_{\mathrm{vm}}\)}
    \State {
    \(\mathcal{L}
    \leftarrow
    \mathcal{L}_{\mathrm{ce}}
    +
    \mathcal{L}_{\mathrm{vm}}\)}
    \State {Update model parameters}

\EndFor

\end{algorithmic}
\end{algorithm}

% =========================================================
% B.6 Loss Reduction and Retrieval Distance
% =========================================================

\subsection{Loss Reduction and Retrieval Distance}
\label{app:loss_reduction}

\smallskip
\noindent\textbf{Retrieval distance.}
For retrieval, we use the part-wise metric embedding
\(z_i\in\mathbb{R}^{C\times N_{\mathrm{part}}}\), where
\[
z_i
=
\begin{cases}
e_i^{\mathrm{corr}}, & \text{with PGFC},\\
e_i, & \text{without PGFC}.
\end{cases}
\]
Given query \(q\) and gallery sample \(g\), the retrieval distance is
\begin{equation}
d(q,g)
=
\frac{1}{N_{\mathrm{part}}}
\sum_{p=1}^{N_{\mathrm{part}}}
\left\|
z_{q,p}-z_{g,p}
\right\|_2.
\label{eq:retrieval_distance}
\end{equation}
The resulting query--gallery distance matrix is used to compute Rank-1 accuracy, mAP, and mINP.
mAP measures the overall ranked-retrieval quality of same-identity samples, whereas mINP emphasizes the rank of the last retrieved positive.

\smallskip
\noindent\textbf{Part-wise triplet-loss reduction.}
{
After the sample-level negative selection in Appendix~\ref{app:vm_details},
the same selected negative indices
\(\mathcal{H}^{\mathrm{vm}}_i\)
are used for every body part.
For each body part \(p\), we retain the triplets whose hinge term
\(s_p(i,a,j)\) in Eq.~\ref{eq:vm_hinge} is positive:
}
\begin{equation}
{
\mathcal{A}^{\mathrm{vm}}_p
=
\left\{
(i,a,j)
\;\middle|\;
\begin{array}{l}
i\in\mathcal{B},\;
a\in\mathcal{P}^{+}_i,\;
j\in\mathcal{H}^{\mathrm{vm}}_i,\\
s_p(i,a,j)>0
\end{array}
\right\}.
}
\label{eq:appendix_vm_active}
\end{equation}

{
Following the baseline active-triplet reduction, the loss for body part \(p\) is
}
\begin{equation}
{
\ell_p^{\mathrm{vm}}
=
\frac{
\displaystyle
\sum_{(i,a,j)\in\mathcal{A}^{\mathrm{vm}}_p}
s_p(i,a,j)
}{
\max\!\left(
1,
|\mathcal{A}^{\mathrm{vm}}_p|
\right)
}.
}
\label{eq:appendix_vm_part_loss}
\end{equation}

{
Thus, if no active triplet exists for a body part, its contribution is zero.
The final view-matched metric loss averages the part-wise losses:
}
\begin{equation}
\mathcal{L}_{\mathrm{vm}}
=
\frac{1}{N_{\mathrm{part}}}
\sum_{p=1}^{N_{\mathrm{part}}}
\ell^{\mathrm{vm}}_p.
\label{eq:appendix_vm_loss}
\end{equation}
{
VM therefore performs negative selection at the sample level, while triplet optimization and loss reduction remain part-wise.
}

% =========================================================
% B.7 Evaluation Protocols
% =========================================================

\subsection{Evaluation Protocols}
\label{app:evaluation_metrics}

CCPG~\cite{li2023ccpg} has two evaluation modes.
ReID pools gallery views and removes only same-identity,
{same-viewpoint}
samples.
Gait evaluation computes viewpoint-pair accuracy and averages off-diagonal viewpoint pairs.
{
CASIA-B*~\cite{yu2006framework,Liang2022GaitEdgeBP} follows the standard condition-wise cross-view protocol for NM, BG, and CL, while SUSTech1K~\cite{shen2023lidargait} follows single-view-gallery cross-view evaluation.
}

% B.7.1 CCPG

\subsubsection{CCPG Evaluation Setup}

For CCPG~\cite{li2023ccpg}, we follow the official evaluation protocols implemented in the OpenGait framework~\cite{fan2023opengait,fan2025opengait}.
CCPG is evaluated under four settings:
CL, UP, DN, and BG, corresponding to full clothing change, upper-clothing change, lower-clothing change, and bag/carrying condition, respectively.
For each setting \(s\), the evaluation specifies query and gallery sequence-type sets
\(T_s^q\) and \(T_s^g\), summarized in Table~\ref{tab:ccpg_eval_settings}.

\begin{table}[t]
\centering
\caption{
CCPG~\cite{li2023ccpg} evaluation settings.
Each setting specifies the query and gallery sequence-type sets.
}
\label{tab:ccpg_eval_settings}
\small
\setlength{\tabcolsep}{10pt}
\begin{tabular}{ccl}
\toprule
Setting & Query \(T_s^q\) & Gallery \(T_s^g\) \\
\midrule
% CL & U0D0BG & U0D0, U1D1, U2D2, U3D3 \\
CL & U0D0, U0D0BG & U1D1, U2D2, U3D3 \\
UP & U3D3   & U0D3 \\
DN & U1D0   & U1D1 \\
BG & U0D0BG & U0D0 \\
\bottomrule
\end{tabular}
\end{table}

Let \(t_i\), \(y_i\), and \(v_i\) denote the sequence type, identity, and viewpoint of sample \(i\).
For setting \(s\),
\begin{equation}
Q_s=\{q\mid t_q\in T_s^q\},
\qquad
G_s=\{g\mid t_g\in T_s^g\}.
\label{eq:ccpg_query_gallery}
\end{equation}

\smallskip
\noindent\textbf{ReID evaluation.}
All gallery views in \(G_s\) are pooled.
For query \(q\), we remove only gallery samples having both the same identity and the same viewpoint:
\begin{equation}
C_s(q)
=
\{g\in G_s\mid (y_g,v_g)\neq(y_q,v_q)\}.
\label{eq:ccpg_reid_gallery}
\end{equation}
Thus, same-identity samples from different viewpoints and different-identity samples from both matched and unmatched viewpoints remain in the ranked gallery.

Let \(\pi_q\) denote the list obtained by sorting \(C_s(q)\) in ascending order of
Eq.~\ref{eq:retrieval_distance}, and define
\[
r_q(k)
=
\mathbf{1}[y_{\pi_q(k)}=y_q].
\]
For a valid query, let
\[
R_q=\sum_k r_q(k)
\]
be the number of remaining positive gallery samples.
ReID Rank-1 is
\begin{equation}
\operatorname{R1}^{\mathrm{ReID}}_s
=
\frac{1}{|Q_s^{\mathrm{val}}|}
\sum_{q\in Q_s^{\mathrm{val}}}
r_q(1).
\end{equation}

For mAP,
\begin{equation}
P_q(k)
=
\frac{1}{k}
\sum_{u=1}^{k}r_q(u),
\quad
AP_q
=
\frac{1}{R_q}
\sum_k P_q(k)r_q(k),
\end{equation}
and
\begin{equation}
\operatorname{mAP}_s
=
\frac{1}{|Q_s^{\mathrm{val}}|}
\sum_{q\in Q_s^{\mathrm{val}}}
AP_q.
\end{equation}

For mINP, let
\begin{equation}
k_{\mathrm{last}}(q)
=
\max\{k\mid r_q(k)=1\}.
\end{equation}
Then
\begin{equation}
INP_q
=
\frac{R_q}{k_{\mathrm{last}}(q)},
\quad
\operatorname{mINP}_s
=
\frac{1}{|Q_s^{\mathrm{val}}|}
\sum_{q\in Q_s^{\mathrm{val}}}
INP_q.
\end{equation}

Rank-1 evaluates only the first retrieved sample, whereas mAP and mINP assess the ordering of the complete positive set.

\smallskip
\noindent\textbf{Gait evaluation.}
Gallery views are not pooled.
For setting \(s\), probe viewpoint \(a\), and gallery viewpoint \(b\),
\begin{equation}
Q_s^a
=
\{q\mid t_q\in T_s^q,\;v_q=a\},
\quad
G_s^b
=
\{g\mid t_g\in T_s^g,\;v_g=b\}.
\end{equation}
The top-1 gallery sample for query \(q\in Q_s^a\) is
\begin{equation}
g_q^*(a,b)
=
\operatorname*{arg\,min}_{g\in G_s^b}
d(q,g).
\end{equation}
The viewpoint-pair accuracy is
\begin{equation}
\operatorname{Acc}_s(a,b)
=
\frac{1}{|Q_s^a|}
\sum_{q\in Q_s^a}
\mathbf{1}[y_{g_q^*(a,b)}=y_q].
\end{equation}
The reported cross-view Rank-1 excludes identical-viewpoint pairs:
\begin{equation}
\operatorname{R1}^{\mathrm{Gait}}_s
=
\frac{1}{|\mathcal{V}|(|\mathcal{V}|-1)}
\sum_{a\in\mathcal{V}}
\sum_{\substack{b\in\mathcal{V}\\b\neq a}}
\operatorname{Acc}_s(a,b).
\end{equation}

% B.7.2 CASIA-B*

\subsubsection{{CASIA-B* Evaluation Setup}}

{
For CASIA-B*~\cite{yu2006framework,Liang2022GaitEdgeBP}, we use the standard 74/50 identity split:
identities 001--074 for training and 075--124 for testing.
The gallery consists of \{nm-01, nm-02, nm-03, nm-04\}.
The NM, BG, and CL probe sets are
\(\{\text{nm-05},\text{nm-06}\}\),
\(\{\text{bg-01},\text{bg-02}\}\), and
\(\{\text{cl-01},\text{cl-02}\}\), respectively.
Evaluation is performed over
\[
\mathcal{V}
=
\{000,018,036,054,072,090,108,126,144,162,180\}.
\]
For each condition, Rank-1 is computed for every probe--gallery viewpoint pair using Eq.~\ref{eq:retrieval_distance}.
Identical-viewpoint pairs are excluded, and the remaining viewpoint-pair accuracies are uniformly averaged to obtain the reported condition-wise Rank-1 accuracy.
}

% B.7.3 SUSTech1K

\subsubsection{SUSTech1K Evaluation Setup}

For SUSTech1K~\cite{shen2023lidargait}, we follow the single-view-gallery evaluation protocol used in OpenGait~\cite{fan2023opengait,fan2025opengait}.
Retrieval is performed separately for each query-viewpoint and gallery-viewpoint pair; gallery samples from different viewpoints are not pooled.

Each sample has a sequence-type label \(t_i\) and viewpoint \(v_i\).
Let \(n_i\) and \(\kappa_i\) denote the sequence index and covariate-condition code of \(t_i\).
The gallery is the normal sequence
\begin{equation}
G
=
\{g\mid n_g=\texttt{00},\;\kappa_g=\mathrm{nm}\}.
\end{equation}
The query conditions are summarized in Table~\ref{tab:sustech_eval_settings}.

\begin{table}[t]
\centering
\caption{
SUSTech1K~\cite{shen2023lidargait} query conditions.
}
\label{tab:sustech_eval_settings}
\small
\setlength{\tabcolsep}{12pt}
\begin{tabular}{cl}
\toprule
Condition \(c\) & Query selection \(M_c(q)\) \\
\midrule
NM & \(n_q=\texttt{01},\;\kappa_q=\mathrm{nm}\) \\
BG & \(\kappa_q=\mathrm{bg}\) \\
CL & \(\kappa_q=\mathrm{cl}\) \\
CR & \(\kappa_q=\mathrm{cr}\) \\
UB & \(\kappa_q=\mathrm{ub}\) \\
UN & \(\kappa_q=\mathrm{uf}\) \\
OC & \(\kappa_q=\mathrm{oc}\) \\
NT & \(\kappa_q=\mathrm{nt}\) \\
Overall & \(n_q\in\{\texttt{01},\texttt{02},\texttt{03},\texttt{04}\}\) \\
\bottomrule
\end{tabular}
\end{table}

For condition \(c\), query viewpoint \(a\), and gallery viewpoint \(b\),
\begin{equation}
Q_c^a
=
\{q\mid M_c(q),\,v_q=a\},
\quad
G^b
=
\{g\in G\mid v_g=b\}.
\end{equation}
Let \(\pi_q^{a,b}\) be the ranked gallery list.
For Rank@\(\,k\),
\begin{equation}
c_q^k(a,b)
=
\mathbf{1}
\left[
\exists r\le k
\text{ such that }
y_{\pi_q^{a,b}(r)}=y_q
\right].
\end{equation}
The viewpoint-pair accuracy is
\begin{equation}
\operatorname{Acc}_c^k(a,b)
=
\frac{1}{|Q_c^a|}
\sum_{q\in Q_c^a}
c_q^k(a,b).
\end{equation}
Let
\(
\Omega=\{(a,b)\in\mathcal{V}^2\mid a\neq b\}.
\)
The reported cross-view Rank@\(\,k\) is
\begin{equation}
\operatorname{Rank@}k_c
=
\frac{1}{|\Omega|}
\sum_{(a,b)\in\Omega}
\operatorname{Acc}_c^k(a,b).
\end{equation}

% =========================================================
% B.8 Computational Overhead
% =========================================================

\subsection{Computational Overhead}
\label{app:computational_overhead}

\begin{table}[t]
\centering
\caption{
{
End-to-end training-time comparison on CCPG.
Changes are measured relative to the DeepGaitV2 baseline.
}
}
\label{tab:training_overhead}
\small
\setlength{\tabcolsep}{8pt}
\begin{tabular}{lcc}
\toprule
{Method} & {Time/iter. (ms)} & {Change (\%)} \\
\midrule
{Baseline}             & {538.904} & {--} \\
{+ NCB}                & {535.853} & {$-0.57$} \\
{+ NCB + VM}           & {538.503} & {$-0.07$} \\
{+ NCB + VM + PGFC}    & {569.934} & {$+5.76$} \\
\bottomrule
\end{tabular}
\end{table}

We measure the computational overhead of each component on CCPG~\cite{li2023ccpg} with DeepGaitV2~\cite{fan2025opengait}.
End-to-end training time is measured on two NVIDIA RTX 4090 GPUs under the same \(P=8,K=16\) setting.
We record 10K consecutive optimizer iterations, including data loading, forward and backward propagation, loss computation, and optimizer updates.
As shown in Table~\ref{tab:training_overhead}, NCB and VM leave the measured end-to-end training time effectively unchanged.
The small negative differences are attributable to normal timing variation rather than an actual computational speedup.
The full framework including PGFC increases training time by 5.76\%.
At inference time, NCB and VM are not used and therefore introduce no additional computation.
PGFC is the only additional component retained for retrieval, adding 432 parameters and an absolute latency increase of 0.624 ms/sample.
Thus, the proposed framework introduces modest training overhead while retaining a lightweight inference pipeline.

% =========================================================
% C. Additional Comparisons and Ablations
% =========================================================

\begin{table}[t!]
\centering
\caption{
Effect of NCB batch composition on CCPG~\cite{li2023ccpg} with DeepGaitV2~\cite{fan2025opengait} under a fixed PK budget.
This is a sampler-only ablation: VM and PGFC are disabled for all variants.
The backbone, identity-based losses, training schedule, and inference protocol are kept unchanged.
}
\label{tab:ncb_composition}
\small
\setlength{\tabcolsep}{5.5pt}
\renewcommand{\arraystretch}{1.03}
\begin{tabular}{c|cccc}
\toprule
\((N_o,|\mathcal{V}_s|,n)\)
& Gait R-1 & ReID R-1 & mAP & mINP \\
\midrule
(4,4,1) & 83.2 & 93.9 & 76.6 & 44.7 \\
(4,1,4) & 80.9 & 92.4 & 60.7 & 24.1 \\
(2,4,2) & \textbf{84.3} & \textbf{94.1} & \textbf{77.6} & 46.2 \\
(1,4,4) & 70.0 & 77.8 & 65.8 & \textbf{47.3} \\
\bottomrule
\end{tabular}
\end{table}

\begin{table*}[t]
\centering
\caption{
Mini-batch relation analysis of standard PK sampling and NCB.
All values are mean ratios averaged over 1,000 iterations with three seeds under the same \(P=8,K=16\) batch setting.
For NCB, we use the default CCPG~\cite{li2023ccpg} decomposition
\((N_o,|\mathcal{V}_s|,n)=(2,4,2)\).
}
\label{tab:ncb_relation_full}
\small
\setlength{\tabcolsep}{8pt}
\renewcommand{\arraystretch}{1.03}
\begin{tabular}{lcccccc}
\toprule
Sampler
& CO Pos.
& SV-CO Pos.
& Entangled Pos.
& Entangled/CO
& SV Neg.
& Valid Anchor \\
\midrule
Standard PK
& 0.867 & 0.096 & 0.771 & 0.889
& 0.110 & 0.781 \\
NCB
& 0.533 & \textbf{0.133} & \textbf{0.400}
& \textbf{0.750} & \textbf{0.250} & \textbf{1.000} \\
\bottomrule
\end{tabular}

\vspace{2pt}
\begin{minipage}{0.98\linewidth}
\footnotesize
CO denotes cross-outfit and SV denotes same-viewpoint.
All pairwise ratios are computed over unordered pairs within each mini-batch, except Valid Anchor.
CO Pos. denotes same-identity positive pairs with different outfits among all positive pairs.
SV-CO Pos. additionally requires the same viewpoint.
Entangled Pos. denotes positives in which outfit and viewpoint change simultaneously.
Entangled/CO denotes entangled positives among cross-outfit positives.
SV Neg. denotes different-identity, same-viewpoint negatives among all negative pairs.
Valid Anchor denotes anchors having both an SV-CO positive and an SV negative.
\end{minipage}
\end{table*}

\section{Additional Comparisons and Ablations}
\label{app:additional_comparisons}

% =========================================================
% C.1 NCB Batch Composition
% =========================================================

\subsection{NCB Batch Composition}
\label{app:ncb_ablation}

We analyze how the internal composition of the NCB sampler affects performance on CCPG~\cite{li2023ccpg} with the DeepGaitV2~\cite{fan2025opengait} backbone.
This is a sampler-only ablation.
All variants use the same DeepGaitV2 model, identity-based losses, training schedule, and inference protocol.
View-Matched Top-\(k\) Negative Mining and PGFC are disabled.
Thus, Table~\ref{tab:ncb_composition} isolates the effect of changing only how NCB allocates the fixed per-identity sample budget,
\(K=N_o|\mathcal{V}_s|n\), where \(N_o\), \(|\mathcal{V}_s|\), and \(n\) denote the number of outfit blocks, shared viewpoints, and sequences sampled for each selected outfit--viewpoint pair, respectively.

We fix \(P=8\) and \(K=16\), following the CCPG training budget used by the DeepGaitV2 baseline setting.
The goal is to understand how the same PK budget should be allocated across outfit diversity, viewpoint diversity, and repeated observations.
Increasing \(N_o\) exposes more cross-outfit supervision, increasing \(|\mathcal{V}_s|\) exposes more shared-viewpoint comparisons, and increasing \(n\) provides repeated observations for each selected outfit--viewpoint relation.

Table~\ref{tab:ncb_composition} shows that the default setting
\((N_o,|\mathcal{V}_s|,n)=(2,4,2)\)
provides the best overall trade-off.
It achieves the highest Gait Rank-1, ReID Rank-1, and mAP while maintaining competitive mINP.
Compared with \((4,4,1)\), the default uses fewer outfit blocks but retains repeated observations for each selected outfit--viewpoint pair, suggesting that simply maximizing outfit and viewpoint diversity is not optimal when each controlled relation is represented by only one sequence.

The two more extreme decompositions further illustrate this trade-off.
The \((4,1,4)\) setting reduces the shared-viewpoint set to a single viewpoint.
Although this provides strong same-viewpoint cross-outfit supervision, its mAP and mINP decrease substantially, suggesting that insufficient viewpoint diversity harms reliable cross-viewpoint ranking.
Conversely, \((1,4,4)\) preserves viewpoint diversity but provides no cross-outfit relation within each identity block; its substantially lower Rank-1 and mAP suggest weaker clothing-robust identity discrimination.
Overall, the default composition balances cross-outfit supervision, shared-viewpoint diversity, and repeated observations under the same PK budget.

% =========================================================
% C.2 Full Mini-batch Relation Statistics
% =========================================================

\subsection{Full Mini-batch Relation Statistics}
\label{app:ncb_relation_full}

Sec.~\ref{sec:ncb_analysis} reports a compact subset of the mini-batch relation statistics.
Here, we provide the complete analysis in Table~\ref{tab:ncb_relation_full} to characterize how NCB changes both positive and negative relations within a mini-batch.
For each sampler, we construct mini-batches with \(P=8\) identities and \(K=16\) samples per identity.
For NCB, the statistics use the default CCPG decomposition
\(K=N_o|\mathcal{V}_s|n\), with
\((N_o,|\mathcal{V}_s|,n)=(2,4,2)\).
We count all unordered pairwise relations within each mini-batch over 1,000 iterations with three seeds.

Standard PK already produces many cross-outfit positive pairs, but most are simultaneously affected by viewpoint changes.
NCB reduces uncontrolled cross-outfit pairing while increasing viewpoint-controlled cross-outfit positives.
Specifically, SV-CO Pos. increases from 0.096 to 0.133, whereas Entangled Pos. decreases from 0.771 to 0.400.
Even after conditioning on cross-outfit pairs, Entangled/CO decreases from 0.889 to 0.750, showing that the reduction is not explained solely by fewer cross-outfit pairs.

NCB also changes the negative-side structure.
SV Neg. increases from 0.110 to 0.250, providing more negative relations in which identity discrimination cannot rely on viewpoint mismatch.
The Valid Anchor ratio increases from 0.781 to 1.000, meaning that every analyzed NCB anchor has access to both a viewpoint-controlled cross-outfit positive and a different-identity same-viewpoint negative.
Together, these statistics show that NCB organizes nuisance relations rather than simply increasing sample diversity.

% =========================================================
% C.3 Alternative Sampling and Mining
% =========================================================

\subsection{Alternative Sampling and Mining Strategies}
\label{app:alternative_sampling_mining}

\smallskip
\noindent\textbf{Sampling strategies.}
Table~\ref{tab:alternative_sampling} compares NCB against Standard PK and three alternative batch-construction strategies on CCPG with DeepGaitV2.
This is a sampler-only comparison: VM and PGFC are disabled for every variant, while the backbone, losses, training schedule, and inference protocol remain unchanged.
GHIS~\cite{zhang2019ghis} constructs batches using globally hard neighboring identities, while Graph Sampling (GS)~\cite{liao2021graphsb} uses an identity-neighbor graph.
We additionally consider \emph{Factorized PK}, which balances viewpoint and outfit exposure within each identity but does not enforce the shared-viewpoint cross-condition relations used by NCB.

\begin{table}[t]
\centering
\caption{
Comparison of batch sampling strategies on CCPG with DeepGaitV2.
VM and PGFC are disabled for all variants; only the batch-construction strategy is changed.
}

\label{tab:alternative_sampling}
\small
\setlength{\tabcolsep}{6.5pt}
\begin{tabular}{lcccc}
\toprule
Sampler & Gait & ReID & mAP & mINP \\
\midrule
GHIS~\cite{zhang2019ghis}
& 68.1 & 84.3 & 54.8 & 18.0 \\
GS~\cite{liao2021graphsb}
& 80.0 & 91.4 & 71.4 & 36.8 \\
Standard PK
& 83.0 & 93.9 & 76.4 & 44.0 \\
Factorized PK
& 83.7 & 93.3 & 76.2 & 44.9 \\
NCB (Ours)
& \textbf{84.3} & \textbf{94.1}
& \textbf{77.6} & \textbf{46.2} \\
\bottomrule
\end{tabular}
\end{table}

NCB outperforms Standard PK and the alternative sampling strategies in this controlled comparison.
The gaps over GHIS and GS show that constructing harder identity groups alone does not reproduce the gains obtained by NCB.
NCB also outperforms Factorized PK, suggesting that balancing viewpoint and outfit exposure alone is insufficient and that explicitly organizing shared-viewpoint cross-condition relations provides additional benefit.
This observation is consistent with the relation statistics in Appendix~\ref{app:ncb_relation_full}.

\smallskip
\noindent\textbf{Negative mining strategies.}
Table~\ref{tab:alternative_mining} compares Global Top-1, View-Matched Top-1, and View-Unmatched Top-1 mining on CCPG with DeepGaitV2.
All variants use the same NCB+PGFC framework.
Global Top-1 selects the closest different-identity negative without a viewpoint constraint, View-Matched Top-1 restricts the candidate pool to the anchor viewpoint, and View-Unmatched Top-1 restricts it to different viewpoints.
We additionally include All-Triplet, Batch-Hard~\cite{hermans2017defense}, and Semi-Hard~\cite{schroff2015facenet} as conventional triplet-mining references.
All-Triplet corresponds to NCB+PGFC without the VM Top-1 restriction.
Batch-Hard and Semi-Hard are included as standard mining baselines; unlike the Global Top-1 versus View-Matched Top-1 comparison, they are not intended as a negative-pool-only controlled ablation.

\begin{table}[t]
\centering
\caption{
Comparison of negative mining strategies on CCPG with DeepGaitV2.
All variants use NCB+PGFC.
Global Top-1 and View-Matched Top-1 use the same positive set and Top-1 hardness criterion and differ only in the negative candidate pool.
}

\label{tab:alternative_mining}
\small
\setlength{\tabcolsep}{5.2pt}
\begin{tabular}{lcccc}
\toprule
Mining & Gait & ReID & mAP & mINP \\
\midrule
All-Triplet
& 86.6 & 95.0 & 79.0 & 47.1 \\
Batch-Hard
& 79.5 & 92.4 & 60.1 & 20.6 \\
Semi-Hard
& 84.3 & 94.1 & 77.7 & 45.7 \\
Global Top-1
& \textbf{87.0} & 95.5 & 79.1 & 46.1 \\
View-Unmatched Top-1
& 86.6 & 95.3 & 78.6 & 45.5 \\
View-Matched Top-1
& 86.8 & \textbf{95.6} & \textbf{79.8} & \textbf{47.9} \\
\bottomrule
\end{tabular}
\end{table}

Global Top-1 achieves the highest Gait Rank-1, although the difference from View-Matched Top-1 is small.
In contrast, View-Matched Top-1 gives the best ReID Rank-1, mAP, and mINP, indicating better ranked retrieval in the pooled-gallery setting.
View-Unmatched Top-1 performs worse on these retrieval-oriented metrics, suggesting that forcing cross-viewpoint negatives does not provide more informative metric supervision.

The conventional All-Triplet, Batch-Hard, and Semi-Hard alternatives also do not improve over View-Matched Top-1.
The most direct evidence for the viewpoint constraint comes from the controlled Global Top-1 versus View-Matched Top-1 comparison: the positive set and Top-1 hardness criterion are unchanged, while only the negative candidate pool differs.
These results suggest that defining negative hardness under matched viewpoints can improve retrieval quality without changing the underlying identity-based metric objective.

% =========================================================
% C.4 Number of View-Matched Negatives
% =========================================================

\subsection{Number of View-Matched Negatives \texorpdfstring{$k$}{k}}
\label{app:vm_k}

We further analyze View-Matched Top-\(k\) Negative Mining by varying the number of selected negatives \(k\).
The experiment uses the full DeepGaitV2 model with NCB and PGFC; all settings other than \(k\) are fixed.

\begin{table}[t]
\centering
\caption{
Effect of the number of view-matched negatives \(k\) on CCPG with DeepGaitV2.
All variants use NCB and PGFC; only \(k\) is changed.
``all'' denotes all view-matched negative candidates.
}
\label{tab:vm_k}
\small
\setlength{\tabcolsep}{7pt}
\begin{tabular}{c|cccc}
\toprule
\(k\) & Gait R-1 & ReID R-1 & mAP & mINP \\
\midrule
1   & \textbf{86.8} & \textbf{95.6} & \textbf{79.8} & 47.9 \\
2   & 86.5 & 95.2 & 79.7 & 47.8 \\
4   & 86.4 & 95.1 & 79.7 & 47.8 \\
8   & 86.0 & 94.7 & 79.7 & \textbf{48.3} \\
16  & 86.7 & 95.1 & 79.5 & 47.5 \\
all & 86.5 & 94.5 & 79.1 & 47.9 \\
\bottomrule
\end{tabular}
\end{table}

As shown in Table~\ref{tab:vm_k}, \(k=1\) provides the best overall trade-off, achieving the highest Gait Rank-1, ReID Rank-1, and mAP.
Increasing \(k\) includes progressively easier same-viewpoint negatives in addition to the closest one and does not improve overall retrieval performance.
Although \(k=8\) gives the highest mINP, its Rank-1 values are lower.
Using all view-matched negatives further reduces ReID Rank-1 and mAP.
We therefore use \(k=1\) as the default setting.

% =========================================================
% C.5 Number of PGFC Groups
% =========================================================

\subsection{Number of PGFC Groups \texorpdfstring{$G$}{G}}
\label{app:pgfc_groups}

We examine the number of channel groups \(G\) in PGFC on CCPG with DeepGaitV2.
All variants use the same full framework and differ only in the number of channel groups.

When \(G=1\), PGFC applies a coarse correction within each body part using a single set of statistics across all channels.
As shown in Table~\ref{tab:pgfc_groups}, increasing \(G\) to 2 and 4 improves retrieval performance, supporting the use of multiple channel subspaces.
However, the improvement is not monotonic.
Although \(G=16\) matches the best Gait Rank-1, its ReID Rank-1, mAP, and mINP are lower than those for \(G=4\).
Thus, increasingly fine channel partitioning is not inherently beneficial; \(G=4\) provides the best overall trade-off and is used by default.

\begin{table}[t]
\centering
\caption{
Effect of the number of channel groups \(G\) in PGFC on CCPG with DeepGaitV2.
}
\label{tab:pgfc_groups}
\small
\setlength{\tabcolsep}{7pt}
\begin{tabular}{c|cccc}
\toprule
\(G\) & Gait R-1 & ReID R-1 & mAP & mINP \\
\midrule
1  & 85.8 & 95.1 & 78.1 & 46.4 \\
2  & 86.3 & 95.2 & 79.6 & 47.6 \\
4  & \textbf{86.8} & \textbf{95.6} & \textbf{79.8} & \textbf{47.9} \\
8  & 86.5 & 95.2 & 79.5 & 47.2 \\
16 & \textbf{86.8} & 95.3 & 79.2 & 46.1 \\
\bottomrule
\end{tabular}
\end{table}

% =========================================================
% C.6 Origins-S
% =========================================================

\subsection{Additional Baseline Reproduction: Origins-S}
\label{app:origins_s}

We additionally consider Origins-S~\cite{huang2025learning}, a recent high-performing method on CCPG.
Because its official implementation and checkpoint were not publicly available at the time of our experiments, we implemented Origins-S based on the methodological details provided in the paper and evaluated it within the same OpenGait-based experimental pipeline used for our reproduced baselines.

\begin{table}[t]
\centering
\caption{
Additional Origins-S~\cite{huang2025learning} results on CCPG.
``Reported'' denotes the results in the original paper, while ``Re-impl.'' denotes our unofficial re-implementation.
``+ Ours'' applies the full proposed framework to this re-implementation.
These results are reported for transparency and excluded from the main quantitative comparison.
}

\label{tab:origins_s}
\small
\setlength{\tabcolsep}{8pt}
\begin{tabular}{lccc}
\toprule
Method & Impl. & Gait R-1 & ReID R-1 \\
\midrule
Origins-S & Reported & 88.6 & 95.8 \\
Origins-S & Re-impl. & 84.1 & 94.2 \\
Origins-S + Ours & Re-impl. & 88.4 & 95.8 \\
\bottomrule
\end{tabular}
\end{table}

Because our unofficial implementation does not exactly reproduce the reported performance, we do not use these results for a direct state-of-the-art comparison.
As summarized in Table~\ref{tab:origins_s}, these results are included for transparency and show that the proposed components also improve this additional reproduced baseline.

% =========================================================
% D. Robustness to Nuisance Metadata
% =========================================================

\section{Robustness to Limited, Noisy, or Missing Nuisance Metadata}
\label{app:metadata_robustness}

% =========================================================
% D.1 Pseudo Metadata and Partial Annotation
% =========================================================

\subsection{Pseudo-Metadata Construction and Partial Annotation}
\label{app:partial_metadata}

We provide the full construction used for the nuisance-annotation experiments in Sec.~\ref{sec:metadata_robustness}.
Pseudo-view and pseudo-clothing partitions are constructed once before gait training and remain fixed throughout training.
Unless otherwise stated, GT nuisance annotations and their class cardinalities are not used to construct these partitions.

\smallskip
\noindent\textbf{Pseudo-view construction.}
We use a fixed ImageNet-pretrained ResNet-50 to extract features from the original RGB observations.
For each sequence, we uniformly sample four frames and mask out the person region using the corresponding silhouettes, so that pseudo-view estimation relies on background cues rather than body appearance.
The resulting ResNet-50 features are averaged at the sequence level, standardized to zero mean and unit variance, reduced to 32 dimensions by PCA, and \(\ell_2\)-normalized before K-means clustering.

We select the number of pseudo-view clusters without GT viewpoint labels or GT viewpoint cardinality.
Specifically, we search
\(N_{\mathrm{cluster}}\in\{4,\ldots,20\}\)
and evaluate each candidate using six GT-free criteria: silhouette coefficient, Calinski--Harabasz index, Davies--Bouldin index, clustering stability measured by ARI across two seeds, cluster-size entropy, and assignment coverage.
Assignment coverage is defined as the fraction of identities for which at least two pseudo-view groups contain two or more sequences.
For each criterion, candidate values are converted to rank percentiles over the candidate cluster numbers, yielding scores in \([0,1]\); the Davies--Bouldin ranking is reversed because lower values are better.
The final score is
\begin{equation}
\begin{aligned}
S(k) ={}&
0.30r_{\mathrm{sil}} + 0.15r_{\mathrm{CH}}
+ 0.20r_{\mathrm{DB}} \\
&+ 0.20r_{\mathrm{ARI}} + 0.10r_{\mathrm{ent}}
+ 0.05r_{\mathrm{cov}}.
\end{aligned}
\end{equation}
Candidates with assignment coverage below \(0.7\) or a minimum cluster proportion below \(0.002\) are discarded.
We select the candidate with the highest composite score, breaking ties by ARI and then silhouette score.
This procedure selects \(N_{\mathrm{cluster}}=11\) on CCPG.

\smallskip
\noindent\textbf{Pseudo-clothing construction.}
For clothing, we uniformly sample eight RGB frames per sequence, retain only foreground pixels inside the silhouette mask, extract ResNet-50 features, and average them to obtain a sequence-level feature.
To reduce identity- and viewpoint-shared components, the features are centered within each identity and pseudo-view group.
They are then standardized, reduced to 16 dimensions using PCA, and \(\ell_2\)-normalized.
Pseudo-clothing groups are constructed independently for each identity using balanced-view K-means.
Balanced-view K-means constrains the assignments within each pseudo-view so that its sequences are distributed across the clothing clusters as evenly as possible, with the number of assigned sequences per cluster differing by at most one.
For each identity, we count the number of sequences assigned to each available pseudo-view, take the median of these counts, round it to the nearest integer, and clip the result to the range \([2,12]\) to determine the number of clothing clusters.
Thus, the cluster count is determined solely from pseudo-view sequence counts, without using GT clothing labels or GT clothing cardinality.
Pseudo-view labels replace the viewpoint metadata used by NCB and VM, whereas pseudo-clothing labels replace the nuisance-condition metadata used by NCB; PGFC is unchanged.
At \(0\%\) annotation availability, no GT nuisance labels are used and the recovered groups are applied directly.

\smallskip
\noindent\textbf{Alignment under partial annotation.}
For the \(25\%\), \(50\%\), and \(75\%\) settings, viewpoint and clothing annotations are independently revealed using nested stratified splits.
For viewpoint, each pseudo-view cluster is assigned to the GT viewpoint occurring most frequently among the revealed samples in that cluster.
Pseudo-clothing clusters are aligned analogously but independently for each identity.
After alignment, a revealed sample uses its GT nuisance label, whereas an unrevealed sample uses the aligned pseudo label.
If a pseudo cluster contains no revealed sample, it remains a separate pseudo group rather than being assigned to an unsupported GT class.
The alignment is recomputed independently for each annotation budget using only the labels revealed at that budget.
The \(100\%\) setting uses the original GT nuisance metadata.

\smallskip
\noindent\textbf{Preprocessing cost.}
Outfit-instance annotations can require sequence-level manual labeling, whereas viewpoint information may sometimes be obtained from camera metadata or acquisition geometry.
When these annotations are unavailable, the pseudo-metadata construction provides an automatic alternative for recovering the nuisance relations required during training.
On CCPG, generating pseudo-view and pseudo-clothing labels for all 8,185 training sequences takes approximately 80 seconds on a single NVIDIA RTX 4090.
This is a one-time preprocessing step; the resulting pseudo labels remain fixed during gait training and introduce no additional inference-time cost.

% =========================================================
% D.2 Corrupted Metadata
% =========================================================

\subsection{Robustness to Corrupted Nuisance Metadata}
\label{app:corrupted_metadata}

We further evaluate robustness when nuisance annotations are available but inaccurate.
Starting from the fully annotated CCPG training set, viewpoint and clothing labels are independently corrupted at rates
\(\rho\in\{5,10,40\}\%\).
For each nuisance factor, corrupted samples are selected in a stratified manner, and each selected annotation is replaced with a different valid nuisance label observed for the same identity.
Identity labels and silhouette inputs remain unchanged, and all other training settings are kept fixed.

\begin{table}[t]
\centering
\caption{
Robustness to corrupted nuisance metadata on CCPG.
Noise denotes the corruption rate applied independently to viewpoint and clothing annotations.
}
\label{tab:corrupted_metadata}
\small
\setlength{\tabcolsep}{7pt}
\begin{tabular}{c|cccc}
\toprule
Noise (\%) & Gait & ReID & mAP & mINP \\
\midrule
0  & 86.8 & 95.6 & 79.8 & 47.9 \\
5  & 86.3 & 95.2 & 79.3 & 47.4 \\
10 & 86.4 & 95.0 & 79.2 & 47.7 \\
40 & 85.6 & 94.8 & 77.7 & 44.0 \\
\bottomrule
\end{tabular}
\end{table}

As shown in Table~\ref{tab:corrupted_metadata}, performance remains close to the clean-metadata setting under mild corruption and degrades as the corruption rate increases.
Even with \(40\%\) corruption, the framework remains above the standard DeepGaitV2 baseline in Gait Rank-1, ReID Rank-1, and mAP.
These results indicate that moderate nuisance-label errors do not eliminate the benefit of nuisance-controlled training, although increasingly corrupted relations reduce its effectiveness.

% =========================================================
% D.3 Non-discrete / Unannotated Viewpoints
% =========================================================

\subsection{Non-discrete or Unannotated Viewpoints}
\label{app:unannotated_viewpoints}

NCB and VM do not fundamentally require semantic camera IDs or manually predefined angular bins.
Instead, they require a relation that identifies samples with sufficiently comparable viewing characteristics for constructing viewpoint-controlled positives and negatives.
When discrete viewpoint annotations are unavailable, we therefore approximate this relation using automatically recovered viewpoint groups.

On CCPG, the pseudo-view groups in Appendix~\ref{app:partial_metadata} are recovered from background RGB features through GT-free clustering without assuming the number of viewpoint classes.
On GREW, where the public release contains no RGB observations, coarse viewpoint structure is instead recovered from silhouette geometry, as described in Appendix~\ref{app:grew_metadata_free}.
These recovered groups are not intended to estimate exact camera angles.
Rather, they provide approximate viewpoint relations that reduce large viewing mismatches within controlled training comparisons.

Accordingly, these experiments should be interpreted as relaxing the requirement for predefined discrete viewpoint labels, rather than as explicitly estimating or modeling continuously varying camera pose.
They show that NCB and VM can operate on data-driven viewpoint groups when manually specified viewpoint categories are unavailable.

% =========================================================
% D.4 GREW
% =========================================================

\subsection{Nuisance-Metadata-Free Adaptation to GREW}
\label{app:grew_metadata_free}

We further examine a more restrictive setting on GREW~\cite{zhu2021grew}, an unconstrained in-the-wild gait benchmark.
Although GREW was collected from RGB surveillance videos, the public release does not provide RGB observations, and the discrete viewpoint and outfit-instance annotations used by our primary formulation are also unavailable.
Unlike the CCPG \(0\%\) experiment, we therefore cannot use RGB appearance cues for pseudo-view or pseudo-clothing estimation.
Instead, we construct approximate nuisance relations using only the released silhouettes and gait representations.

\smallskip
\noindent\textbf{Silhouette-based pseudo-view construction.}
For each sequence, we average the binary silhouette frames pixel-wise to obtain a sequence-level silhouette representation.
The representation is vectorized, reduced to 100 dimensions using PCA, and standardized using statistics from the GREW training set.
To suppress identity-specific body-shape components, we subtract the mean feature of each identity from its sequence features and re-standardize the resulting residual features.

Without using viewpoint or condition annotations, or their class cardinalities, we search
\(N_{\mathrm{cluster}}\in\{4,\ldots,20\}\)
using the same GT-free clustering criterion as in Appendix~\ref{app:partial_metadata}.
The criterion selects \(N_{\mathrm{cluster}}=5\) on GREW.
The recovered clusters are treated as coarse viewpoint groups rather than semantic camera-angle categories.

\smallskip
\noindent\textbf{Latent condition relations.}
We preserve the original GREW DeepGaitV2 batch budget of \(P=32\) identities and \(K=4\) sequences per identity.
The sampled identities are rearranged into four groups of eight to increase the availability of compatible pseudo-view observations.
Within each group, we select the pseudo-view pair supported by the largest number of identities, where an identity supports a pair only if it contains at least two sequences in each pseudo-view.
Ties are resolved by prioritizing less frequently used viewpoint pairs, with random selection used only for remaining ties; reference-viewpoint usage is also balanced.

For a fully supported identity, we use
\((N_o,|\mathcal{V}_s|,n)=(2,2,1)\),
which preserves the original \(K=4\) budget.
We first obtain embeddings from a frozen DeepGaitV2 baseline trained on the GREW training split and \(\ell_2\)-normalize the flattened representations.
Within the reference pseudo-view, the pair of sequences with the largest Euclidean distance is selected as latent condition references \(A\) and \(B\).
Because the pair is selected within the same pseudo-view, its difference is less likely to be dominated by large viewpoint variation.

In the target pseudo-view, we select two distinct sequences \(A'\) and \(B'\) through one-to-one assignment minimizing
\[
d(A,A') + d(B,B').
\]
A complete block is therefore
\([A,B,A',B']\).
Importantly, \(A\) and \(B\) are not assumed to represent semantic clothing categories.
They serve only as latent condition references for constructing approximate nuisance relations across comparable viewpoints.
If an identity does not support a complete block, we retain any valid controlled relation that can be constructed and fill the remaining slots using standard PK sampling.
If no valid relation exists, we fall back entirely to standard PK sampling rather than forcing an unsupported condition correspondence.

\smallskip
\noindent\textbf{Diagnostic validation on CCPG.}
Before applying this silhouette-only construction to GREW, we use CCPG as a diagnostic dataset to examine whether the recovered relations reflect useful nuisance structure.
For this diagnostic only, we set \(N_{\mathrm{cluster}}=10\) to match the ten annotated CCPG viewpoint groups, while withholding all sequence-level viewpoint and clothing labels during relation construction.
The GT labels are used only afterward to evaluate the recovered relations; this diagnostic setting is not used to determine the GREW cluster cardinality.

\begin{table}[t]
\centering
\caption{
Diagnostic evaluation of silhouette-only nuisance-relation recovery on CCPG.
Sequence-level GT nuisance labels are withheld during construction and used only for evaluation.
}
\label{tab:ccpg_relation_recovery}
\small
\setlength{\tabcolsep}{8pt}
\begin{tabular}{lc}
\toprule
Metric & Result (\%) \\
\midrule
Pseudo-view precision & 86.88 \\
Pseudo-view recall & 72.72 \\
Per-slot clothing consistency & 79.51 \\
Complete \(A/B\) correspondence & 52.52 \\
\bottomrule
\end{tabular}
\end{table}

\begin{table}[t]
\centering
\caption{
GREW~\cite{zhu2021grew} results without RGB observations or nuisance annotations.
The proposed adaptation uses automatically recovered pseudo-view and latent-condition relations.
}
\label{tab:grew_metadata_free}
\small
\setlength{\tabcolsep}{7pt}
\begin{tabular}{lcccc}
\toprule
Method & R-1 & R-5 & R-10 & R-20 \\
\midrule
DeepGaitV2 & 78.1 & 88.0 & 91.0 & 93.2 \\
DeepGaitV2 + Ours
& \textbf{80.3} & \textbf{89.2}
& \textbf{91.8} & \textbf{93.7} \\
\bottomrule
\end{tabular}
\end{table}

As shown in Table~\ref{tab:ccpg_relation_recovery}, the recovered pseudo-view assignments achieve 86.88\% precision and 72.72\% recall.
For the inferred condition relations, per-slot clothing consistency reaches 79.51\%, while 52.52\% of complete \(A/B\) correspondences preserve the underlying clothing relation.
These results confirm that the silhouette-only relations are imperfect and should not be interpreted as recovered semantic nuisance labels.
They nevertheless indicate that the restricted modality can recover nuisance structure that is sufficiently informative for constructing approximate training relations.

\smallskip
\noindent\textbf{Application to GREW.}
Following the DeepGaitV2 GREW training protocol in OpenGait, we train DeepGaitV2 + Ours (NCB+VM+PGFC) from scratch; the frozen baseline is used only for feature extraction during relation construction.
As shown in Table~\ref{tab:grew_metadata_free}, using the recovered pseudo-view and latent-condition relations, our adaptation improves DeepGaitV2 Rank-1 from 78.1\% to 80.3\% and improves all reported Rank-\(k\) metrics.
This experiment is more restrictive than the CCPG pseudo-metadata setting because the public GREW release provides neither RGB observations nor semantic nuisance annotations.
The result therefore supports a narrower conclusion: the nuisance relations required by NCB and VM do not necessarily need to originate from manually annotated semantic categories; approximate data-driven relations can still provide useful training structure in this silhouette-only setting.

% =========================================================
% E. Additional Retrieval Analyses
% =========================================================

\section{Additional Retrieval Analyses}
\label{app:additional_retrieval}

% =========================================================
% E.1 Same-viewpoint Error / NCB Retrieval Diagnosis
% =========================================================

\subsection{Same-Viewpoint Error and NCB Retrieval Diagnosis}
\label{app:ncb_retrieval_diagnosis}

Sec.~\ref{sec:ncb_analysis} directly analyzes how NCB changes the relation structure of a mini-batch.
Here, we complement that analysis by examining how the resulting supervision affects ranked retrieval and the remaining Rank-1 errors.
For this diagnosis, we compare the standard DeepGaitV2 PK baseline with the NCB-only variant; VM and PGFC are disabled.

Let \(\hat g_1(q)\) denote the top-ranked gallery sample for query \(q\) under the CCPG ReID protocol, and define the set of Rank-1 error queries as

\begin{equation}
\mathcal{E}
=
\left\{
q
\mid
y_{\hat g_1(q)}\neq y_q
\right\}.
\label{eq:error_query_set_app}
\end{equation}

Among these errors, we measure the fraction for which the incorrectly retrieved sample is observed from the same viewpoint as the query:

\begin{equation}
R_{\mathrm{sv}}
=
\frac{1}{|\mathcal{E}|}
\sum_{q\in\mathcal{E}}
\mathbf{1}
\left[
v_{\hat g_1(q)}=v_q
\right].
\label{eq:same_view_error_ratio_app}
\end{equation}

\begin{table}[t]
\centering
\caption{
Retrieval diagnosis on CCPG~\cite{li2023ccpg} with DeepGaitV2~\cite{fan2025opengait}.
The NCB variant changes only the sampler.
The same-viewpoint error ratio is computed among Rank-1 error queries; lower is better.
}
\label{tab:ncb_retrieval_diagnosis}
\small
\setlength{\tabcolsep}{12pt}
\renewcommand{\arraystretch}{1.0}
\resizebox{\linewidth}{!}{
\begin{tabular}{lccc}
\toprule
Metric & Standard PK & NCB & \(\Delta\) \\
\midrule
Gait R-1 \(\uparrow\) & 83.0 & \textbf{84.3} & \(+1.3\) \\
ReID R-1 \(\uparrow\) & 93.9 & \textbf{94.1} & \(+0.2\) \\
mAP \(\uparrow\) & 76.4 & \textbf{77.6} & \(+1.2\) \\
mINP \(\uparrow\) & 44.0 & \textbf{46.2} & \(+2.2\) \\
Same-viewpoint error \(\downarrow\) & 31.5 & \textbf{29.6} & \(-1.9\) \\
\bottomrule
\end{tabular}
}
\end{table}

As shown in Table~\ref{tab:ncb_retrieval_diagnosis}, NCB improves both mAP and mINP, indicating that its benefit extends beyond retrieving a single correct identity at Rank-1.
The same-viewpoint error ratio also decreases from 31.5\% to 29.6\%, meaning that same-viewpoint impostors account for a smaller fraction of the remaining Rank-1 failures.
Together with the mini-batch relation statistics in Appendix~\ref{app:ncb_relation_full}, these results are consistent with NCB improving identity discrimination under controlled viewpoint relations.

% =========================================================
% E.2 Positive-Side Distance Diagnosis
% =========================================================

\subsection{Positive-Side Distance Diagnosis}
\label{app:positive_distance}

We further analyze same-identity positive distances by separating positive pairs according to outfit and viewpoint relations.

As shown in Table~\ref{tab:positive_distance_app}, NCB reduces positive distances for same-outfit/different-viewpoint, different-outfit/same-viewpoint, and different-outfit/different-viewpoint pairs.
These results are consistent with improved intra-identity compactness under nuisance-controlled supervision.

\begin{table}[t]
\centering
\caption{
Positive-side distance diagnosis on CCPG~\cite{li2023ccpg} with the DeepGaitV2~\cite{fan2025opengait} baseline.
This is a sampler-only diagnosis: the NCB variant applies only the NCB sampler, while View-Matched Top-\(k\) Negative Mining and PGFC are disabled.
\textit{Same} and \textit{Diff.} denote whether a same-identity positive pair shares the same outfit or viewpoint.
\(\Delta=\mathrm{NCB}-\mathrm{Standard~PK}\), so negative values indicate reduced positive distance.
}
\label{tab:positive_distance_app}
\footnotesize
\setlength{\tabcolsep}{2pt}
\renewcommand{\arraystretch}{0.95}
\begin{tabular*}{\columnwidth}{@{\extracolsep{\fill}}llccc@{}}
\toprule
Outfit & Viewpoint & Standard PK & NCB & \(\Delta\) \\
\midrule
Same & Diff. & 0.950 & 0.935 & $-$0.015 \\
Diff. & Same & 0.874 & 0.865 & $-$0.009 \\
Diff. & Diff. & 1.022 & 1.012 & $-$0.010 \\
\bottomrule
\end{tabular*}
\end{table}

% =========================================================
% E.3 Rank-based Retrieval Curves
% =========================================================

\subsection{Rank-based Retrieval Curves up to Rank-100}
\label{app:rank_curves}

We further analyze ranked retrieval behavior on CCPG ReID using two complementary rank-based curves.
For this analysis, \(\mathcal{Q}^{\mathrm{val}}\) denotes the union of valid ReID queries over the four CCPG settings, and
\(r_q(k)\) and \(k_{\mathrm{last}}(q)\) follow the definitions in Appendix~\ref{app:evaluation_metrics}.

First, CMC@\(k\) measures whether at least one same-identity gallery sample appears within the top-\(k\) ranks:
\begin{equation}
\mathrm{CMC}(k)
=
\frac{1}{|\mathcal{Q}^{\mathrm{val}}|}
\sum_{q\in\mathcal{Q}^{\mathrm{val}}}
\mathbf{1}
\left[
\exists r\leq k
\ \mathrm{s.t.}\
r_q(r)=1
\right].
\label{eq:cmc_rank_curve}
\end{equation}
This reflects how early the first positive sample is retrieved.

Second, Last-positive Recall@\(k\) measures whether all remaining same-identity gallery samples for a query are retrieved within the top-\(k\) ranks:
\begin{equation}
\mathrm{LPR}(k)
=
\frac{1}{|\mathcal{Q}^{\mathrm{val}}|}
\sum_{q\in\mathcal{Q}^{\mathrm{val}}}
\mathbf{1}
\left[
k_{\mathrm{last}}(q)\leq k
\right].
\label{eq:lpr_rank_curve}
\end{equation}
Unlike CMC, this metric does not count a query as successful when only one positive is retrieved early.
It is therefore a stricter diagnostic of whether all same-identity samples are ranked near the front and is closely related to mINP.

As shown in Fig.~\ref{fig:rank_curves}, our framework consistently improves both curves for GaitBase and DeepGaitV2.
The CMC curves show improved early positive retrieval, while the Last-positive Recall curves show a clearer separation, with our method retrieving all positives within smaller ranks for more queries.
This indicates that nuisance-controlled learning improves not only first-positive retrieval but also the ranking of the complete same-identity set.

\begin{figure*}[t]
\centering
\includegraphics[width=0.8\textwidth]{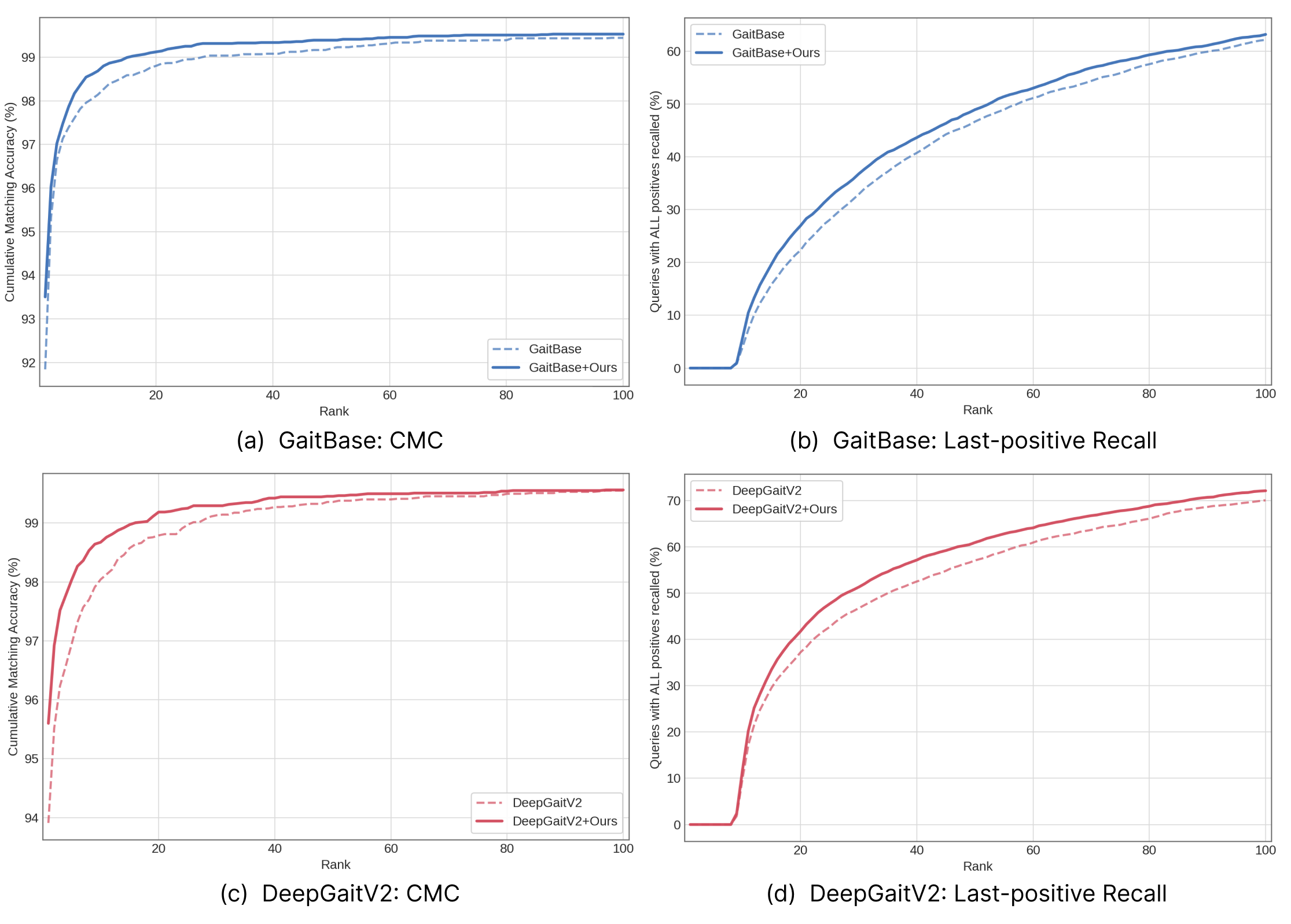}
\caption{
Rank-based retrieval curves on CCPG~\cite{li2023ccpg} ReID up to Rank-100.
CMC@\(k\) measures whether at least one same-identity gallery sample is retrieved within the top-\(k\) ranks, while Last-positive Recall@\(k\) measures whether all remaining same-identity gallery samples are retrieved within the top-\(k\) ranks.
Our framework improves both first-positive retrieval and complete positive recall for GaitBase and DeepGaitV2.
}
\label{fig:rank_curves}
\end{figure*}

% =========================================================
% F. Additional Qualitative Analyses
% =========================================================

\section{Additional Qualitative Analyses}
\label{app:additional_qualitative}

% =========================================================
% F.1 Failure-to-Success Retrieval
% =========================================================

\subsection{Failure-to-Success Retrieval Examples}
\label{app:retrieval}

Fig.~\ref{fig:additional_f2s} shows failure-to-success retrieval examples on CCPG~\cite{li2023ccpg} under the CL, DN, UP, and BG settings,
following the evaluation protocol described in Appendix~\ref{app:evaluation_metrics}.
We use DeepGaitV2~\cite{fan2025opengait} and GaitBase~\cite{fan2023opengait} as the original baselines.
For each query, we visualize the Rank-1 retrieval result of the original baseline and the result after applying our full framework to the same baseline.
Here, ``Ours'' denotes the corresponding baseline equipped with our full framework, i.e., DeepGaitV2+Ours or GaitBase+Ours.
RGB frames are included only for visual interpretation; all models are trained and evaluated using silhouette inputs.

These examples illustrate failure cases in which nuisance-induced contour similarity can mislead baseline retrieval.
For example, in the GaitBase example under UP, the baseline retrieves an impostor with a similar head/ponytail-like contour and loose upper-body silhouette, whereas GaitBase+Ours retrieves the correct identity despite substantial changes in viewpoint and upper-body contour.
This example illustrates that the proposed framework can rank the identity-consistent sample even when another identity exhibits stronger coarse silhouette similarity.
Overall, these qualitative examples are consistent with reduced reliance on clothing-induced silhouette shortcuts.

\begin{figure*}[t]
\centering
\includegraphics[width=0.85\textwidth]{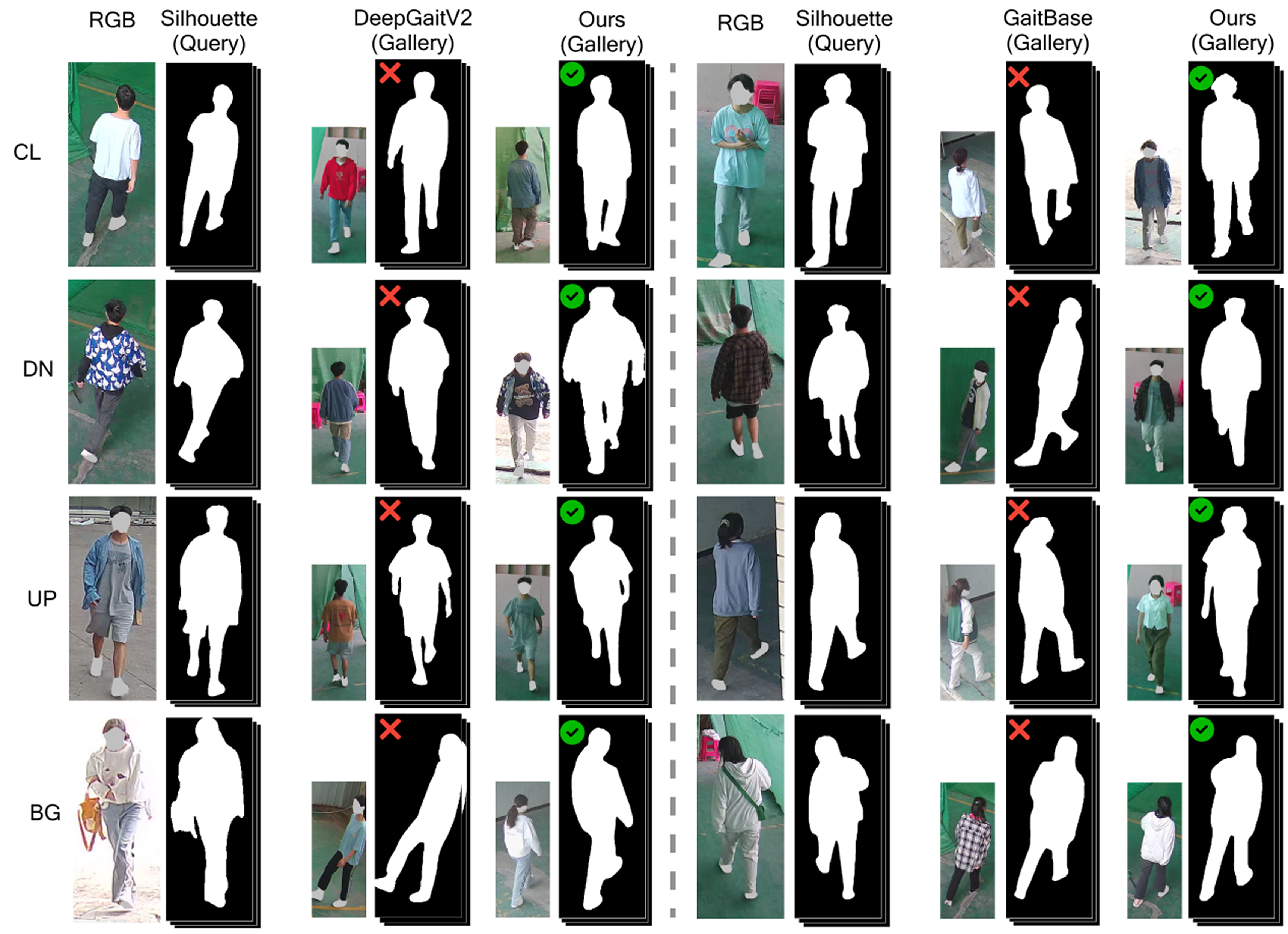}
\caption{
Additional failure-to-success retrieval examples on CCPG~\cite{li2023ccpg}.
For each query under CL, DN, UP, and BG, we show the Rank-1 result of the original baseline and the Rank-1 result after applying our full framework to the same baseline.
``Ours'' denotes DeepGaitV2+Ours or GaitBase+Ours, depending on the corresponding baseline.
RGB frames are shown only for visual interpretation; all models are trained and evaluated using silhouette inputs.
}
\label{fig:additional_f2s}
\end{figure*}

\begin{figure*}[t]
\centering
\includegraphics[width=0.9\linewidth]{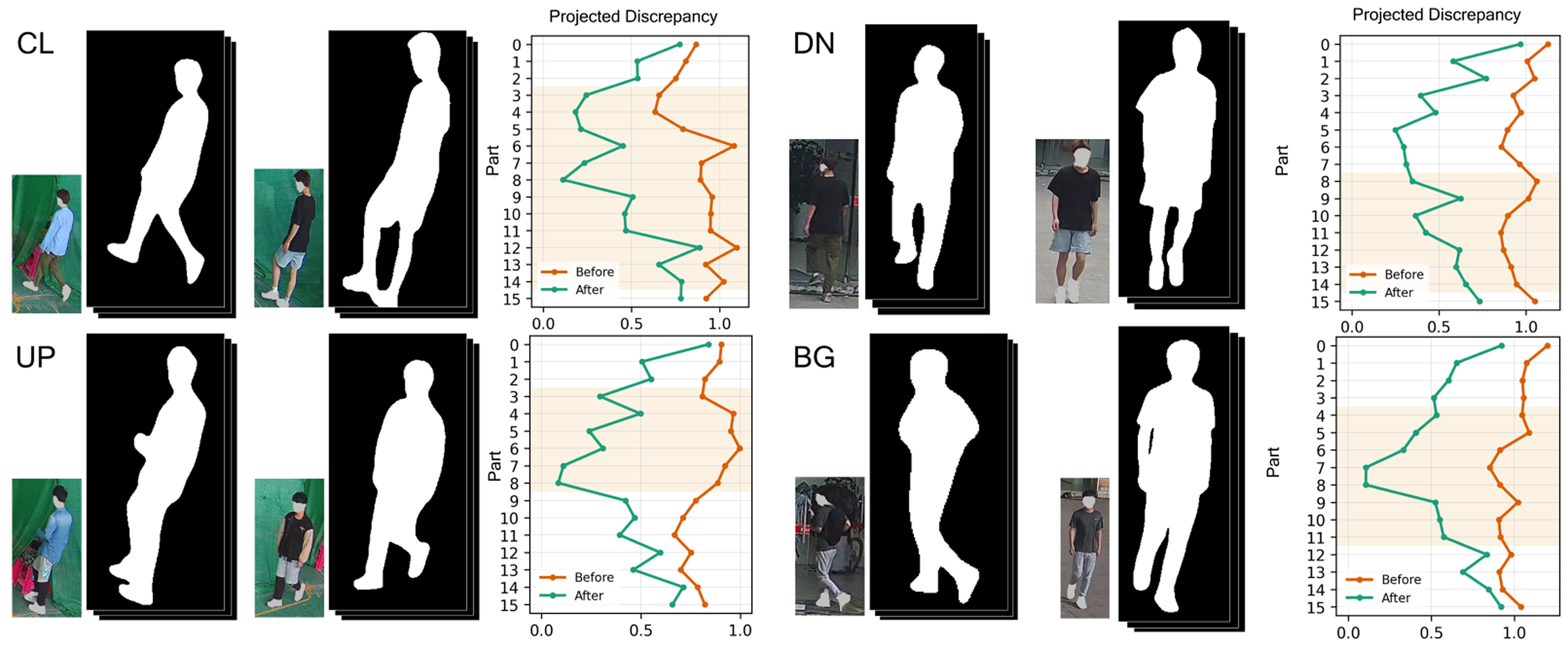}
\caption{
Additional projected-discrepancy examples for PGFC on CCPG~\cite{li2023ccpg} with the DeepGaitV2~\cite{fan2025opengait} model.
For each same-identity query--gallery pair, we compute the original part-wise discrepancy direction and project the corrected discrepancy onto the same direction.
The orange and green curves denote the discrepancy before and after PGFC, respectively.
PGFC reduces the discrepancy component along this empirical appearance-sensitive direction, particularly around body parts affected by clothing, carrying conditions, or silhouette contour changes, while retaining non-zero residual differences.
}
\label{fig:app_projected_discrepancy}
\end{figure*}

% =========================================================
% F.2 Additional PGFC Discrepancy
% =========================================================

\subsection{Additional PGFC Discrepancy Analysis}
\label{app:pgfc-vis}

Fig.~\ref{fig:app_projected_discrepancy} provides additional projected-discrepancy examples for PGFC on CCPG~\cite{li2023ccpg} with the DeepGaitV2~\cite{fan2025opengait} model, extending the analysis in Sec.~\ref{sec:pgfc_analysis}.
Following the definition in Sec.~\ref{sec:pgfc_analysis}, the original query--gallery discrepancy direction is used as an empirical proxy for appearance-induced feature variation.
The orange and green curves denote the projected discrepancy before and after PGFC, respectively.
Across examples, PGFC shifts the projected discrepancy toward smaller values, indicating that it reduces the component of the query--gallery difference aligned with this empirical appearance-sensitive direction.

\begin{figure*}[t]
\centering
\includegraphics[width=0.8\textwidth]{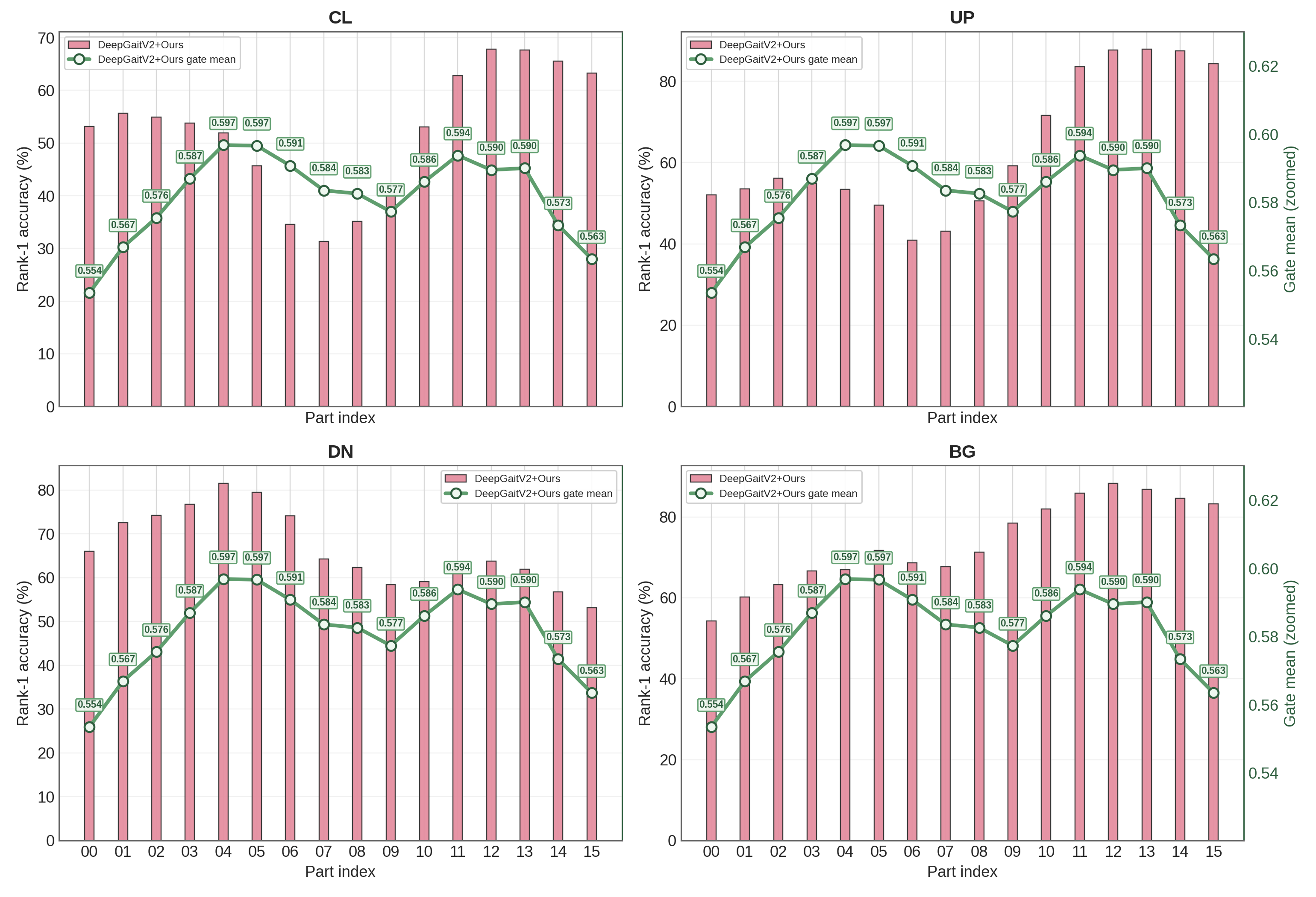}
\caption{
Condition-wise part reliability of DeepGaitV2~\cite{fan2025opengait} equipped with our full framework on CCPG~\cite{li2023ccpg} under CL, UP, DN, and BG.
Bars denote single-part Rank-1 accuracy, and the line denotes the mean PGFC gate response for each body part.
For numerical comparison, the 16 horizontal parts are grouped from top to bottom into upper parts (00--05), middle parts (06--10), and lower parts (11--15).
The most reliable body regions vary substantially across nuisance conditions.
}
\label{fig:app_pgfc_gate}
\end{figure*}

The reduction is not uniform across body parts: larger changes appear around regions where clothing, carrying conditions, or silhouette contour changes strongly affect the observed shape.
At the same time, PGFC does not drive the projected discrepancy to zero.
This behavior is consistent with PGFC performing selective correction rather than collapsing all query--gallery differences; the remaining discrepancy can still contain both identity-related and residual nuisance variation.

% =========================================================
% F.3 Condition-wise Part Reliability
% =========================================================

\subsection{Condition-wise Part Reliability}
\label{app:condition_part_reliability}

Fig.~\ref{fig:app_pgfc_gate} reports condition-wise part reliability for DeepGaitV2~\cite{fan2025opengait} equipped with our full framework on CCPG~\cite{li2023ccpg}.
We group the 16 horizontal body parts from top to bottom into upper parts (00--05), middle parts (06--10), and lower parts (11--15).

A clear condition-dependent pattern emerges.
Under UP, lower-body parts are substantially more reliable than upper-body parts (86.0\% vs.\ 53.0\% mean single-part Rank-1), whereas DN reverses this trend, with upper-body parts outperforming lower-body parts (74.9\% vs.\ 59.1\%).
CL causes broader degradation across body parts, while BG preserves relatively strong lower-body reliability despite carrying-induced contour changes.
These results support the motivation for part-wise rather than spatially uniform feature correction.

% =========================================================
% G. Limitations
% =========================================================

\section{Limitations}
\label{app:limitations}

Although the experiments in Sec.~\ref{sec:metadata_robustness} and Appendix~\ref{app:metadata_robustness} substantially relax the dependence on manually annotated nuisance labels, they do not eliminate the assumptions required to recover useful nuisance-controlled relations during training.
The \(0\%\) annotation experiment on CCPG uses an RGB-assisted pseudo-metadata pipeline and therefore assumes access to RGB observations during a one-time preprocessing stage.
When RGB is unavailable, as in the public GREW setting, view groups and latent condition relations must instead be inferred from silhouette geometry and a frozen gait representation.
These recovered relations are coarser, are not guaranteed to correspond to semantic viewpoint or clothing categories, and their quality depends on the initial representation.

The framework also requires sufficient per-identity sequence diversity and overlapping observations across views and nuisance conditions.
With very few sequences or highly imbalanced view coverage, reliable shared-view blocks or cross-view condition correspondences may not be available.
In these cases, NCB retains any valid controlled relations that can be constructed and otherwise falls back partly or entirely to standard PK sampling.
Consequently, the benefit of nuisance control may diminish in highly sparse settings.

Our data-driven view grouping also does not explicitly estimate camera pose or model continuously changing viewpoint within a sequence.
It should therefore be interpreted as an approximation that groups observations with sufficiently similar viewing characteristics, rather than as a complete solution to continuous viewpoint variation.

Finally, the pseudo-view and pseudo-condition partitions are estimated before gait training and remain fixed.
Errors in the recovered nuisance structure are therefore not corrected jointly with the gait representation.
Future work could investigate end-to-end nuisance-relation discovery that jointly adapts the representation and the nuisance partition, particularly when only sparse silhouette observations are available.
No nuisance metadata or RGB observations are required at inference time.

% =========================================================
% H. Broader Impact
% =========================================================

\section{Broader Impact and Responsible Use}
\label{app:responsible_use}

This work studies gait recognition, which can be used for long-distance person search and surveillance.
Although our experiments are limited to public benchmarks and silhouette-based evaluation, the underlying task can raise privacy, consent, and misuse concerns if deployed in real-world systems.
Potential risks include unauthorized identification, tracking, or monitoring of individuals.

Our method is intended for benchmark research on robust gait representation learning under clothing and viewpoint changes.
Any real-world deployment should follow applicable laws, institutional review procedures, consent requirements, and privacy-preserving data governance.
In particular, gait recognition systems should not be used for unauthorized surveillance or identification, and deployment should include appropriate safeguards, auditing, and human oversight.

% =========================================================
% I. AI Assistance
% =========================================================

\section{Use of AI Assistance}
\label{app:ai_assistance}

No large language model or other AI assistant is used as a component of the proposed method, for dataset construction, for data filtering, for generating experimental results, or for evaluation.
Any use of writing or editing assistance is limited to improving presentation quality.
The authors are responsible for all content, claims, equations, figures, tables, and experimental results in this paper.

\end{document}